\documentclass[10pt]{article}

\usepackage[letterpaper,textwidth=5.5in,textheight=9in,centering]{geometry}
\usepackage[T1]{fontenc}
\usepackage[utf8]{inputenc}
\usepackage{times}
\usepackage{microtype}
\usepackage{booktabs,tabularx,array}
\usepackage{titlesec}
\titleformat{\section}{\large\bfseries}{\thesection}{0.8em}{}
\titleformat{\subsection}{\normalsize\bfseries}{\thesubsection}{0.8em}{}
\titleformat{\subsubsection}{\normalsize\bfseries}{\thesubsubsection}{0.8em}{}
\titlespacing*{\section}{0pt}{10pt plus 4pt minus 2pt}{4pt plus 2pt}
\titlespacing*{\subsection}{0pt}{8pt plus 3pt minus 2pt}{3pt plus 1pt}
\titlespacing*{\subsubsection}{0pt}{6pt plus 2pt minus 2pt}{2pt plus 1pt}
\titlespacing*{\paragraph}{0pt}{4pt plus 2pt minus 1pt}{0.8em}
\makeatletter\@secpenalty=0\makeatother % avoid short pages before section headings

\makeatletter
\renewcommand{\@maketitle}{%
  \vbox{%
    \hsize\textwidth \linewidth\hsize
    \vskip 0.1in
    \hrule height 4pt
    \vskip 0.25in \vskip -\parskip
    \centering
    {\LARGE\bfseries \@title\par}
    \vskip 0.29in \vskip -\parskip
    \hrule height 1pt
    \vskip 0.22in
    {\normalsize \@author\par}
    \vskip 0.25in
  }%
}
\renewenvironment{abstract}{%
  \vskip 0.05in
  \centerline{\large\bfseries Abstract}
  \vspace{0.3ex}
  \begin{quote}}{\par\end{quote}\vskip 1ex}
\makeatother
\usepackage{amsmath,amssymb,mathtools}
\numberwithin{equation}{section}

\usepackage{subcaption}
\usepackage{xcolor}
\usepackage{graphicx}
\usepackage{booktabs}
\usepackage{array,placeins}
\usepackage{tikz}
\usetikzlibrary{arrows.meta,positioning,calc}
\usepackage{pgfplots}
\pgfplotsset{compat=1.18}
\usepackage{enumitem}
\setlist{itemsep=2pt,topsep=2pt,parsep=0pt}
\usepackage{caption}
\newcommand{\panel}[4]{%
  \IfFileExists{#1}{\includegraphics[width=#2]{#1}}{%
    \fbox{\parbox[c][#3][c]{\dimexpr#2-2\fboxsep-2\fboxrule\relax}{\centering\small #4}}}}

 \PassOptionsToPackage{numbers, compress}{natbib}
\usepackage[square]{natbib}
\definecolor{linkred}{rgb}{0.55,0.10,0.10}
\definecolor{citeblue}{rgb}{0.08,0.28,0.60}
\usepackage[colorlinks=true,linkcolor=linkred,citecolor=citeblue,urlcolor=citeblue]{hyperref}
\usepackage[capitalize,noabbrev]{cleveref}

\newcommand{\E}{\mathbb{E}}
\newcommand{\cL}{\mathcal{L}}

\newcommand{\cV}{\mathcal{V}}
\newcommand{\gc}{\gamma_{\mathrm{c}}}
\newcommand{\normtwo}[1]{\lVert #1\rVert_2}
\newcommand{\normF}[1]{\lVert #1\rVert_{\mathrm F}}

\DeclareMathOperator{\diag}{diag}

\DeclareMathOperator{\tr}{tr}
\DeclareMathOperator{\GELU}{GELU}

\newif\ifcomments
\commentstrue
\ifcomments
  \def\JC#1{[{\bfseries JC: }{\color{brown}#1}]}
  \def\DJ#1{[{\bfseries DJ: }{\color{blue}#1}]}
  \def\IK#1{[{\bfseries IK: }{\color{purple}#1}]}
    
  \newcommand{\NOTE}[1]{[{\bfseries To do: }{\color{orange!80!black}#1}]}
\else
  \def\JC#1{}\def\DJ#1{}\def\IK#1{}
  \newcommand{\NOTE}[1]{}
\fi

\title{Landau theory of regularized neural networks:\\ critical exponents and initialization }

\author{%
  \textbf{Joydeep Chakravarty}$^{1,5}$\qquad
  \textbf{Diksha Jain}$^{2}$\qquad
  \textbf{Ioanna Kourkoulou}$^{2}$\qquad
  \textbf{Alexander Maloney}$^{3,4}$\\[1.2ex]
  {\small
  $^{1}$Department of Physics, Harvard University, Cambridge, MA, USA\\
  $^{2}$Department of Applied Mathematics and Theoretical Physics, University of Cambridge, UK\\
  $^{3}$Department of Physics, Syracuse University, Syracuse, NY, USA\\
  $^{4}$Institute for Quantum and Information Sciences, Syracuse University, Syracuse, NY, USA\\
  $^{5}$Department of Physics, McGill University, Montr\'eal, QC, Canada\\[0.8ex]
  \href{mailto:joydeepchakravarty@fas.harvard.edu}{\text{joydeepchakravarty@fas.harvard.edu}},\;
  \href{mailto:dj428@cam.ac.uk}{\text{dj428@cam.ac.uk}},\;
  \href{mailto:ik344@cam.ac.uk}{\text{ik344@cam.ac.uk}},\;
  \href{mailto:admalone@syr.edu}{\text{admalone@syr.edu}}}%
}
\begin{document}

\maketitle
{\renewcommand\thefootnote{}\begin{NoHyper}\footnotetext{Authors are listed in alphabetical order. All authors contributed equally to this work.}\end{NoHyper}}

\begin{abstract}
%While 
%When training a deep neural network, t
The weights of %the 
a trained neural network can go from non-zero values to zero as the strength of the %strong the 
regularization is varied %  . 
% When a neural network is trained with a regularizer of strength $\gamma$, the trained weights vanish once $\gamma$ exceeds 
beyond a critical threshold. This phase transition can be classified using Landau theory, with the order of the phase transition depending on the degree of the regularizer relative to the network depth. %For 
Continuous phase transitions occur when the degree of the regularizer equals depth, and 
%we can classify the phase transitions using %the powerful formalism of
%Landau theory, and %where we can 
related scaling exponents can be derived using mean-field theory and confirmed experimentally.
%Further, beyond mean-field theory, w
%We also show that 
This mean-field theory provides a novel approach to weight initialization, in some cases leading to faster and more effective training.
%. Specifically, mean-field-informed initialization offers advantages for networks with %linear and 
%ReLU activations compared 
% as opposed to conventional initialization schemes.
% We outline relations between scaling exponents that continue to hold beyond the quartic Landau form.
\end{abstract}

% =====================================================================
\newpage
\tableofcontents
\section{Introduction}
\label{sec:intro}

Neural networks are usually trained by minimizing a loss function that contains a data term and a regularizer. The data term measures how well the network fits the training set, and the regularizer %, for example weight decay, 
keeps the weights small \citep{Krogh:1992,Loshchilov:2019}. The regularization strength $\gamma$ sets the balance between the two. For small $\gamma$ the trained network learns a signal from the data. For large $\gamma$ the global minimum of the training loss has all weights equal to zero, and the network predicts zero for every input. We call the regime in which the network learns the \textit{nontrivial} phase, and the regime in which it does not the \textit{trivial} phase.

Going from one phase to the other by changing $\gamma$ is a phase transition. As in physics, phase transitions of different types are possible, and in some cases there is no transition at all. When the trained weights jump to zero at a finite $\gamma$ the transition is ``first order" (or discontinuous), as in the melting of ice. When they decrease continuously and vanish at a critical value $\gc$, the transition is continuous, as for a magnet that loses its magnetization at its critical temperature. \citet{ziyin2023} found both types in deep linear networks with $L_2$ weight decay and noisy hidden units. In their work the transition is continuous with one hidden layer and discontinuous when there are more hidden layers. We explain this depth dependence, and we show that the continuous transition returns at any depth once the degree of the regularizer is matched to the depth. 
% Multiplicative noise such as dropout does not change this picture.

Near a continuous transition many quantities behave as powers of the distance to the critical point. For example, for a magnet the magnetization vanishes as a power of the difference between the temperature and its critical value. These powers are called \textit{critical exponents}, and they do not depend on most microscopic details. In physics, such phase transitions are best described by \textit{Landau theory} that uses a \textit{mean-field} approximation, which describes a system through its average behaviour. This theory predicts the order of a transition as well as the values of critical exponents and the universal relations among them \citep[see \citep{Landau:1937,LandauLifshitz:1980} and the textbooks by][]{kardar_book,Pathria:2011}.

In this paper, we argue that similar scaling exponents appear when neural networks are trained with a regularizer, and we develop a theory that governs and predicts them. The exponents describe how the training loss and the trained weights behave as the regularization strength approaches its critical value. They are different from the exponents of neural scaling laws, which describe how the test loss decreases as models and datasets grow \citep{Hestness:2017,Kaplan:2020,Hoffmann:2022,Bahri:2021,Maloney:2022} (see also \citep{Muennighoff:2023,Caballero:2022,Brown:2020,Rae:2021,Chowdhery:2022,Fedus:2021,Du:2022,Clark:2022,Bi:2024, Sardana:2024,Ye:2024,Krajewski:2024,Shuai:2024,McCandlish:2018,Shallue:2019,Alabdulmohsin:2022,Tay:2022,Filipovich:2022,Rosenfeld:2019,Henighan:2020,Hernandez:2021,Gordon:2021,Ghorbani:2021,Isik:2024,Kalajdzievski:2024,Lin:2024,Gu:2023,Serrano:2024,Hilton:2023,Gao:2022,Zhai:2021,Dehghani:2023,Aghajanyan:2023,Fan:2023,Liang:2024,Yin:2024,Shukor:2025}).

% \footnote{Scaling laws have been explained through model-limited and data-limited regimes \citep{Bahri:2021} and through solvable models \citep{Maloney:2022}. They have been refined for compute-optimal training \citep{Muennighoff:2023,Caballero:2022}, used to design large language models \citep{Brown:2020,Rae:2021,Chowdhery:2022,Fedus:2021,Du:2022,Clark:2022,Bi:2024}, extended to inference cost, data mixtures and batch size \citep{Sardana:2024,Ye:2024,Krajewski:2024,Shuai:2024,McCandlish:2018,Shallue:2019,Alabdulmohsin:2022,Tay:2022,Filipovich:2022}, and measured in many other settings \citep{Rosenfeld:2019,Henighan:2020,Hernandez:2021,Gordon:2021,Ghorbani:2021,Isik:2024,Kalajdzievski:2024,Lin:2024,Gu:2023,Serrano:2024,Hilton:2023,Gao:2022,Zhai:2021,Dehghani:2023,Aghajanyan:2023,Fan:2023,Liang:2024,Yin:2024,Shukor:2025}.} Those exponents concern held-out performance as a function of resources. Ours concern the training loss and the trained weights as a function of the regularization strength.

We further show that the effective solution to the loss minimization problem predicted by Landau theory has a practical side.  For linear networks, the mean-field solution can be computed directly from empirical data moments by solving a scalar equation, avoiding the need for iterative optimization and significantly reducing computational cost. For nonlinear networks, we use the mean-field solution to guide weight initialization, providing theoretically motivated starting points for training. In our experiments on ReLU networks, starting from the mean-field scale gives a lower final test error than the best standard initialization in most of the settings we scanned, mainly at small learning rates. In the settings where mean-field scale does not give good final test loss, it still gives lower test error early in training.

Sharp changes during training are also seen when other quantities, such as the width of the network, are varied \citep{Baum:1988,Bubeck:2020,Zhou:2022,Diaconis:1984, Spigler:2019,Geiger:2019,Belkin:2019} but we find that the phase transition picture remains intact even after varying network width, the input dataset, the learning rate, etc. Ideas from statistical physics have been applied to other aspects of learning as well, such as  grokking \citep{Rubin:2024grokking,Ersoy:2026}, feature learning \citep{Seroussi:2023thermodynamic}, self-supervised learning \citep{Ziyin:2023ssl}, the dynamics of stochastic gradient descent \citep{Ziyin:2025neuralthermodynamics}, the statistical mechanics of learning  \citep{Seung:1992,Watkin:1993,Engel:2001,Bahri:2020}, collective learning \citep{ArolaFernandez:2024collective}, and linear recurrent networks \citep{Proca:2025lrnn}. As we were completing this work, three related works have also appeared; see \citep{Tadjimuratov:2026radial}, \citep{Ladewig:2026} (see also \citep{Ersoy:2025,Ersoy:2025hierarchy}), and \citep{Wang:2026}.
%\AM{add related work on bridge penalties, which I think is equivalent where the observation of different types of phases was observed.  all the landau stuff, critical exp, and applications are new so we can emphasize}

\subsection{Setup and results}
\label{sec:methods-results}

Our primary result is that Landau theory can be used to classify these phase transitions and to determine their scaling exponents, which we verify numerically in Section \ref{sec:numerical-exponents}. Beyond providing a theoretical framework for loss landscapes %learning dynamics, 
mean-field theory also offers practical benefits by guiding weight initialization, enabling faster and more efficient neural network training, as detailed in various experiments in Section \ref{sec:init}.  Like in physical systems, we describe the phases with an order parameter, which vanishes in the trivial phase and is nonzero in the nontrivial one.

Specifically, we train a network $f_W$ with weight matrices $W=(W_1,\dots,W_K)$, which produces a scalar $y$ as output from input dataset $x$, by minimizing the mean squared error (MSE) plus a degree-$q$ regularizer,
\begin{equation}
  \cL_\gamma(W) = \E\big[(f_W(x)-y)^2\big] + \gamma\sum_{\ell=1}^{K}\normF{W_\ell}^{q},
  \qquad q>0,\quad \gamma\ge 0 .
  \label{eq:objective1}
\end{equation}
Here $\E$ denotes the average over the training dataset, $\normF{\cdot}$ is the Frobenius norm, $K$ is the total number of layers and $L_2$ weight decay corresponds to $q=2$. 

In the trivial phase the global minimum of \cref{eq:objective1} is a network with all weight matrices equal to zero. In the nontrivial phase it has nonzero weights and a loss below $\E[y^2]$. A quantity that vanishes in the trivial phase but not in the nontrivial one, such as the size of the trained weights, is an \textit{order parameter} in physics terms, which we will denote by $b$. \Cref{tab:dictionary} lists the correspondence with thermodynamics.

\begin{figure}[t]
\centering
\begin{subfigure}[t]{0.49\textwidth}
  \centering
  \includegraphics[width=\linewidth]{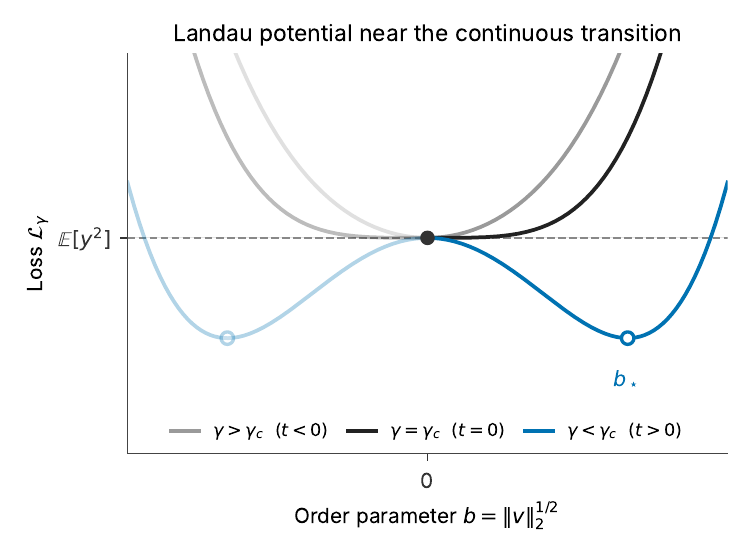}
  \caption{}
  \label{fig:landau1}
\end{subfigure}\hfill
\begin{subfigure}[t]{0.49\textwidth}
  \centering
  \includegraphics[width=\linewidth]{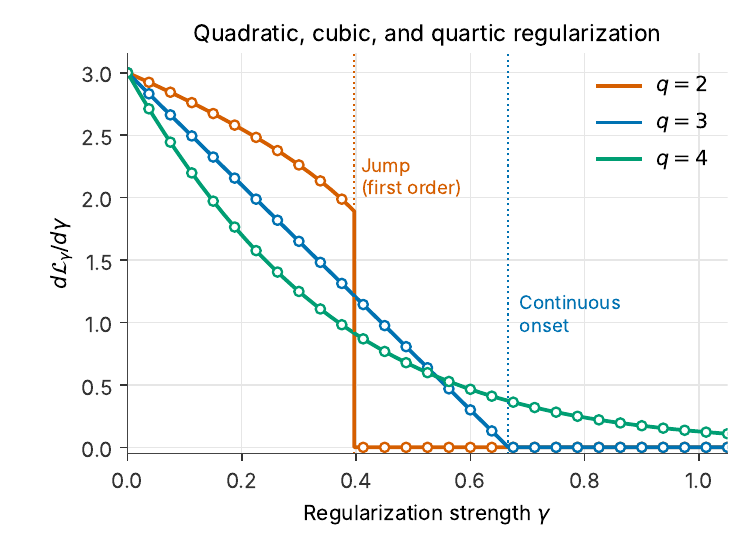}
  \caption{}
  \label{fig:order-parameter}
\end{subfigure}
\caption{(a)~Landau potential \eqref{eq:intro-landau} near the continuous transition at $q=K$ (schematic). For $\gamma>\gc$ the only minimum is the zero-weight network $b=0$, with loss $\E[y^2]$ (dashed line). At $\gamma=\gc$ the potential is quartic near the origin. For $\gamma<\gc$ a nontrivial minimum $b_\star>0$ appears continuously and has a lower loss. The faded half $b<0$ is the mirror image, drawn for comparison with the usual symmetric Landau potential; since $b$ is the norm of weight matrices, it is positive and hence only the right half is realized by the network. (b) The derivative of loss w.r.t. $\gamma$ against the regularization strength for a linear network with $K=3$. As expected from \eqref{eq:classification}, this quantity jumps discontinuously for $q<K$, has a finite continuous transition for $q=K$ and has no transition for $q> K$. }
\label{fig:reduction}
\end{figure}

In the standard Ehrenfest classification of phase transitions, the order of a phase transition is defined by which of the derivatives of the ``free energy'' with respect to temperature jumps discontinuously -- here the equivalent would be looking at the derivatives of the minimized loss with respect to $\gamma$. At a first-order transition the trained weights jump, hence the slope jumps as well, and $\cL_{\min}(\gamma)$ has a kink as shown in Figure \ref{fig:order-parameter}. At a continuous transition the slope is continuous, and in our examples the curvature jumps instead.  

\begin{table}[h]
\centering
\small
\begin{tabular}{@{}ll@{}}
\toprule
Training problem & Thermodynamics \\
\midrule
minimum training loss $\cL_{\min}(\gamma)$ & free energy \\
regularization strength $\gamma$ & temperature \\
trivial / nontrivial phase & disordered / ordered phase \\
size $b$ of the trained weights & order parameter \\
\bottomrule
\end{tabular}
\caption{Thermodynamic dictionary. Strong regularization favours the trivial phase in the same way as high temperature favours the disordered phase.}
\label{tab:dictionary}
\end{table}

We start by asking when the regularizer causes a transition, and of which order.  Deep linear networks admit the following classification\footnote{$L_2$ weight decay has $q=2$, and therefore gives a second order (continuous) transition with one hidden layer ($K=2$) and a first order (discontinuous) one at greater depth, which explains the result of \citet{ziyin2023}. Choosing a  regularizer of degree $q = K$ restores the continuous transition at any depth.}: 

\begin{equation}
\begin{aligned}
  q<K&\quad\Longrightarrow\quad\text{finite first-order transition},\\
  q=K&\quad\Longrightarrow\quad\text{finite continuous transition},\\
  q>K&\quad\Longrightarrow\quad\text{no finite transition to the zero-weight network}.
\end{aligned}
\label{eq:classification}
\end{equation}
We refer the reader to \cref{sec:classification-all} for the details.

% We start by asking when the regularizer causes a transition, and of which order. In a deep linear network the output depends only on the product of the weight matrices, which defines an effective weight vector $v = W_K\cdot\cdot\cdot W_1$. Many choices of weights give the same $v$. If we minimize the degree-$q$ regularizer over all such choices, we obtain an induced regularizer proportional to $\normtwo{v}^{q/K}$, where $\normtwo{v}$ is the norm of the effective weight vector. Near $v=0$ the data term in \ref{eq:objective1} lowers the loss linearly in $\normtwo{v}$, while the effective regularizer raises it as a power $q/K$ of the same scale -- the order of the transition therefore is determined by the competition of the two terms. It is discontinuous (first order) for $q<K$ and continuous (second order) for $q=K$, while there is no transition for $q>K$ (see \cref{sec:classification-all} and \cref{fig:reduction}).As $q/K$ increases towards one, the first order transitions become weaker and end at a continuous one, much as the boiling line of a liquid ends at a critical point.

The same argument extends to nonlinear networks. As we detail in \cref{sec:classification-all}, for positively homogeneous activations (such as ReLU) an analogous classification holds at any depth. For smooth odd activations, such as $\tanh$, we find that continuous \emph{local} transitions can also occur at higher depth. However, their critical exponents need not coincide with those of the quartic Landau form, as illustrated explicitly by the depth-two $\tanh$ network of \cref{sec:numerical-exponents}. We further find that adding dropout or changing details of the network's architecture does not alter this classification.

Next, we study the scalings near the continuous transition (\cref{sec:critical}). There, the minimized loss of a linear network takes the standard quartic Landau form
\begin{equation}
  \mathcal L (b)= \mathcal{L}_0-Kt\,b^2+A_e\,b^4+\dots
  \label{eq:intro-landau}
\end{equation}
% Linear networks, homogeneous networks and $\tanh$ networks with one hidden layer give the quartic form $p=2$ and the familiar mean-field exponents $(\alpha,\beta,\gamma_\chi,\delta)=(0,\tfrac12,1,3)$. The power $p$ is set by whichever term first stabilizes the growing weights, and other values occur: in deeper $\tanh$ networks the cubic part of the activation gives $p=1+2/K$, and tuning the activation gives a tricritical point with $p=3$. These are still Landau theories, without fluctuations, but in different classes. For all $p$ the exponents satisfy the Rushbrooke, Widom and Griffiths relations, which follow from a homogeneity hypothesis alone.

where $t= \gamma_c-\gamma$% \AM{switched sign to agree with later formulas}
, $b$ is the order parameter, the coefficients $\mathcal{L}_0$ %, $K$ 
and $A_e$ depend on the input dataset and $\cdots$ refer to higher order corrections% \AM{shouldn't $K$ be removed from this list? it doesn't depend on input dataset}
. The training loss for networks with nonlinear homogeneous or odd activations also has a similar form. The network undergoes a phase transition from an unlearned to a learned phase as $t$ changes sign, as shown in Figure \ref{fig:landau1}.  We show that the exponents satisfy the standard  scaling relations, which follow from a homogeneity hypothesis alone, for every stabilizing power and not only for the quartic form. We verify these predictions numerically by measuring the critical exponents across networks of varying depths, widths, and activation functions and using different datasets. We find that the measured exponents are consistent with the mean-field predictions across the settings considered. 

For deep linear networks, part of our classification has a counterpart in statistics. Bridge regression penalizes a regression coefficient by a power of its absolute value \citep{FrankFriedman:1993,Fu:1998,KnightFu:2000}. As the penalty grows, the estimate jumps to zero when the power is below one. It goes to zero continuously when the power equals one, which is the lasso, and it never reaches zero when the power is above one \citep{Fan:2001,Antoniadis:2001}. Weight decay on a product of factors is known to act as a bridge penalty on the product \citep{Grandvalet:1998,Hoff:2017,Tibshirani:2021,Dai:2021}. In our setting the induced penalty $K\gamma\normtwo{v}^{q/K}$ in \eqref{eq:effective-loss} is such a penalty on the norm of the end-to-end weights, with power $q/K$, and the three cases above become the three cases of \eqref{eq:classification}. What is new here is the Landau description, with an order parameter, critical exponents and the relations between them. Its extension to nonlinear networks and its use for initialization are also new.

In \cref{sec:init}, we investigate whether the solutions obtained
from Landau theory can be used to improve the training of neural
networks. We perform experiments on the California Housing
regression dataset, following the standard train--test procedure,
where model parameters are determined using only the training
data and performance is evaluated on a held-out test set.

For linear networks with $q=K$, the mean-field
(MF) solution can be computed directly from empirical moments
of the training data, giving the global minimum of the training
loss without requiring gradient-based optimization. Remarkably,
this solution achieves test mean squared error (MSE) comparable
to or better than iterative training, while reducing the
computational cost by more than two orders of magnitude in the
settings examined. For networks with ReLU activation functions, the MF description
does not determine the globally optimal weight directions.
Instead, we use it to obtain an initial weight scale and
subsequently train the network using stochastic gradient
descent (SGD). We compare this approach with conventional
initialization schemes, including He, Xavier, orthogonal,
LSUV, and GradInit. To systematically assess their performance,
we scan over different learning rates and regularization
strengths, comparing the methods under common training budgets. In our experiments, we find that MF-based initializations
achieve lower mean final test MSE than the best conventional
initialization at small learning rates. We also find
that MF-based initialization can provide an advantage during
the early stages of training, even when its final test MSE
is not the lowest.

Overall, these experiments suggest that the mean-field
description can provide either a direct solution for linear
networks or a useful starting point for nonlinear network
training, with the benefits depending on the network and
training hyperparameters (see \cref{fig:landau-linear-elapsed-time,fig:landau-relu-final-mse} for instance).

\section{Classification of the transitions}
\label{sec:classification-all}

\subsection{Deep linear networks}
\label{sec:linear}

Let us begin with a linear network with $K$ trainable matrices, including the output layer,
\begin{equation}
  f_W(x)=W_KW_{K-1}\cdots W_1\,x,\qquad W_\ell\in\mathbb{R}^{d_\ell\times d_{\ell-1}},
  \label{eq:linear-network}
\end{equation}
with input dimension $d_0=d$ and scalar output, $d_K=1$. A network with $D$ hidden layers has $K=D+1$. The network computes $f_W(x)=v^\top x$ with $v^\top=W_K\cdots W_1$. Let $\Sigma=\E[xx^\top]$ and $c=\E[xy]$, and assume $\Sigma\succ0$ and $c\neq0$ \footnote{These assumptions require that no input feature can be written exactly as a linear combination of the others, and that at least one feature has a nonzero cross-moment with the target.}. The MSE term of the loss function \eqref{eq:objective1} is given by
\begin{equation}
  \E\big[(v^\top x-y)^2\big]=\E[y^2]+v^\top\Sigma v-2c^\top v .
  \label{eq:data-loss}
\end{equation}
It depends only on $v$, while the regularizer depends on how $v$ is split across the layers. If every hidden layer has width at least one, the minimum of the regularizer over all factorizations of $v$ is reached by aligned rank-one factors with equal Frobenius norms (see Appendix \ref{app:induced}),
\begin{equation}
  \normF{W_1}=\cdots=\normF{W_K}=\normtwo{v}^{1/K}.
  \label{eq:balanced}
\end{equation}
% The lower bound follows from the submultiplicativity of the Frobenius norm and the inequality between the arithmetic and geometric means, and an explicit factorization attains it (Appendix \ref{app:induced}). 
After this minimization the loss is a function of $v$ alone,
\begin{equation}
  \cL^{\min}_\gamma(v)=\E[y^2]+v^\top\Sigma v-2c^\top v+K\gamma\normtwo{v}^{q/K}.
  \label{eq:effective-loss}
\end{equation}

% At the minimizing factorization the weight size and the effective weight vector are related by $\rho^q=K\normtwo{v}^{q/K}$; at $q=K$, $\rho^K=K\normtwo{v}$. The output, a product of $K$ matrices, scales as the $K$-th power of the weights.

Splitting $v$ into its norm and direction vector ($v=\normtwo{v}\,u$, with $\normtwo{u}=1$),  we define the order parameter as the norm $b^2\equiv \normtwo{v}$. As previously stated, $b$ is zero in the trivial phase and positive in the nontrivial one. The minimized training loss takes the following form (see \ref{app:landau-form})
\begin{equation}
  \cL^{\min}_\gamma(u;b)= \E[y^2]+ (u^\top\Sigma u)\,b^4-2(c^\top u)\,b^2+K\gamma\, b^{2q/K}.
  \label{eq:radial}
\end{equation}
Near $b=0$ the data term lowers the loss at most quadratically in $b$, while the regularizer grows as $b^{2q/K}$. This gives the classification given in \eqref{eq:classification}:

\begin{enumerate}[label=\arabic*.,leftmargin=1.6em]
  \item If $q<K$, the regularizer grows faster than the data term can decrease near zero, so $b=0$ is a strict local minimum for every $\gamma>0$. The value of $b$ at the global minimum is nonzero at small $\gamma$ and jumps discontinuously to zero at a finite $\gamma_*$, hence we have a first order phase transition. Because $b=0$ stays locally stable, gradient descent started from small weights can remain in the trivial phase even below $\gamma_*$. For weight decay with two or more hidden layers, this makes the zero-weight network a bad local minimum \citep{Ziyin:2022exact}. More generally, regularization changes the critical points of the loss of linear networks \citep{Taghvaei:2017,Mehta:2022}. As $q\to K^-$, we have $\gamma_*\to\gc$: the first order transition weakens and ends at a continuous one, as the boiling transition line of a liquid ends at a critical point.
  \item If $q=K$, the minimized loss is strictly convex. Its unique minimizer goes to zero continuously at
  \begin{equation}
    \gc=\frac{2\normtwo{c}}{K},
    \label{eq:gamma-c}
  \end{equation}
  giving a second order phase transition.
    \item If $q>K$, the minimized loss is strictly convex, and its unique minimizer is nonzero for every finite $\gamma$,
    \begin{equation}
    b^2\simeq\Big(\frac{2\normtwo{c}}{q\gamma}\Big)^{K/(q-K)}.
    \end{equation}
    It vanishes only as $\gamma\to\infty$, so there is no transition.
  
\end{enumerate}
\subsection{Multiplicative noise}
\label{sec:noise}

One might wonder whether including dropout noise in the network will change the structure of the equations above, and hence this classification.  We will find that this is not the case. We add Bernoulli dropout with drop probability $p_\ell$ and average the loss over both the data and the noise. Let each unit $j$ of hidden layer $\ell$ be multiplied by an independent random factor $\epsilon^{(\ell)}_j$ with mean $1$ and variance $\nu_\ell=p_\ell/(1-p_\ell)$, meaning networks in which a few units carry most of the signal are penalized (Appendix \ref{app:noise}). This agrees with the known effect of dropout, which pushes the hidden units towards equal norms \citep{Mianjy:2018}. Ref. \citep{MianjyArora:2019} derive the regularizer that dropout induces in deep linear networks. Minimizing over the weights at fixed $v$ again gives an exact effective loss,
\begin{equation}
  \cL^{\min}_{\gamma,\nu}(u;b)=\E[y^2]+(1+\bar\nu)\,(u^\top\Sigma u)~ b^4-(2c^\top u) b^2+K\gamma b^{2q/K},
  \qquad 1+\bar\nu=\prod_{\ell=1}^{K-1}\Big(1+\frac{\nu_\ell}{d_\ell}\Big),
  \label{eq:noise-loss}
\end{equation}
with $\nu_\ell=0$ for layers without noise. The noise only replaces $\Sigma$ by $(1+\bar\nu)\Sigma$, and its effect decreases as the noisy layers become wider. It leaves the linear data term and the induced regularizer unchanged, so the classification still holds and $\gc$ is still \eqref{eq:gamma-c}. Near $\gc$ the trained $b$ is smaller by a factor $\sqrt{1+\bar\nu}$. At a first-order transition the noise moves the transition to weaker regularization, $\gamma_*\to(1+\bar\nu)^{-(1-q/K)}\gamma_*$. Since the noise is averaged inside the training objective, it changes the effective loss rather than acting as a thermal fluctuation.
\subsection{Nonlinear activations}\label{nonlinear-sec}
 We now show how the classification of these phase transitions also applies to networks trained with nonlinear activation functions. As the next subsections explain, in the cases when the activation is a positively homogeneous function or parity-odd, the classification generalizes.
 
\subsubsection{Positively homogeneous activations}
\label{sec:homogeneous}

 With a nonlinear activation $\phi_\ell$ applied at layer $\ell$,  there is no effective weight vector like $v$ above, so instead we separate the overall size of the weights from the rest. We write
\begin{equation}
  W_\ell=\rho\,V_\ell,\qquad \rho^q=\sum_{\ell=1}^{K}\normF{W_\ell}^{q},\qquad \sum_{\ell=1}^{K}\normF{V_\ell}^{q}=1 ,
  \label{eq:rho-V}
\end{equation}
where $\rho$ is the total size of the weights as measured by the regularizer, so that the regularization term is exactly $\gamma\rho^q$, and the normalized weights $V=(V_1,\dots,V_K)$ carry everything except the overall size. These lie on the compact set $\cV_q=\{V:\sum_\ell\normF{V_\ell}^q=1\}$, and training minimizes over both $\rho$ and $V$. 

An activation $\phi_\ell$ is positively homogeneous of degree $p_\ell>0$ if $\phi_\ell(az)=a^{p_\ell}\phi_\ell(z)$ for all $a\ge0$. If every activation in the network has this property, scaling all weights by $\rho$ scales the output by a fixed power of $\rho$,
\begin{equation}
  f_{\rho V}(x)=\rho^{H_D}f_V(x),\qquad H_D=1+\sum_{\ell=1}^{D}\prod_{j=\ell}^{D}p_j.
  \label{eq:output-scaling}
\end{equation}
$H_D$ hence captures the total degree of homogeneity of the network, as a result of the composition of various activation functions happening in $f_{\rho V}$; for example, $H_D=K$ when all $p_\ell=1$, as for linear and ReLU networks. For such homogeneous networks we will define our order parameter in terms of the weight size $\rho$ and the degree $H_D$, through
\begin{equation}
    b^2 \equiv \rho^{H_D}.
\end{equation}

Doing so allows us to recover the same Landau structure as in \eqref{eq:radial}. With $M_V=\E[y\,f_V(x)]$ and $S_V=\E[f_V(x)^2]$, the loss is exactly
\begin{equation}
  \cL_\gamma(b,V)=\E[y^2]-2M_V b^2 +S_V b^4 +\gamma b^{2q/H_D} .
  \label{eq:homogeneous-loss}
\end{equation}

Comparing the different powers of $b$ in the above equation gives a classification with complete analogy to \eqref{eq:classification} for the global minimum:
\begin{equation}
\begin{aligned}
  q<H_D&\quad\Longrightarrow\quad\text{discontinuous transition (first order) at a finite }\gamma_*,\\
  q=H_D&\quad\Longrightarrow\quad\text{continuous transition (second order) at }\gc=2M_*\; \footnote,\\
  q>H_D&\quad\Longrightarrow\quad\text{no transition: the minimizing solution is nonzero for every finite }\gamma .
\end{aligned}
\label{eq:homogeneous-classification}
\end{equation}

\footnotetext{Here we take $M_*=\max_{V\in\cV_q}M_V$ and assume $M_*>0$, which means the network can produce at least one function positively correlated with the target.}

For a linear network $M_*=\normtwo{c}/K$, which gives back \eqref{eq:gamma-c}. ReLU networks are also homogeneous with $H_D=K$, so they follow the same classification\footnote{weight decay on depth-$L$ ReLU nets induces a quasi-norm with $p=2/L$ \citep{Ongie:2026}}. However, the exact minimizing solution differs from the simple linear one (the ReLU activation function is explicitly $\phi(z)=\max(z,0)$, which distinguishes positive from negative inputs).  This becomes important in our numerical experiments of \cref{sec:init}.

\subsubsection{Smooth activations}
\label{sec:analytic}

Most activations used in practice are not homogeneous but are smooth at zero. We consider activations with
\begin{equation}
  \phi(0)=0,\qquad \phi'(0)\neq0,
  \label{eq:analytic-conditions}
\end{equation}
analytic near zero, possibly mixed with linear or ReLU-like layers. Such a network behaves like a linear one after Taylor expanding: every activation acts through its slope $\phi'(0)$, and the output is of order $\rho^K$. As in \cref{sec:homogeneous}, we measure the size of the weights by
\begin{equation}
  b^2=\rho^{K},
  \label{eq:b-analytic}
\end{equation}
so that $b^2$ is the overall scale of the output term. Like the linear case, near $b=0$ the data lower the loss in proportion to $b^2$, while the regularizer raises it in proportion to $b^{2q/K}$. Comparing the two powers gives the same classification as in \eqref{eq:classification}, but the statements concern the local minimum near zero, not necessarily the global one. For $q<K$ the transition is discontinuous. For $q>K$ there is no transition. The case $q=K$ is the only one that needs a closer look.

\paragraph{The order of the transition at \texorpdfstring{$q=K$}{q=K}:}
\label{sec:order}
At $q=K$ the loss decreases as the weights grow below $\gc$, and something else in the loss must eventually stop them. Taylor expanding the network near zero weights and minimizing over the directions $V$ schematically gives the following loss
\begin{equation}
  \cL(b)=\E[y^2]-\big(\gamma_c-\gamma\big)\,b^2+\sum_{j\ge1}C_j\,b^{\,2+2j/K}.
  \label{eq:full-expansion}
\end{equation}
The $b^2$ term comes from the linearized network, in which each smooth activation is replaced by its slope $\phi'(0)$ at zero.   The coefficients $C_j$ collect all other contributions at each order, from all layers together. For the first correction, the following two terms compete:
\begin{itemize}[leftmargin=1.4em,itemsep=1pt]
  \item \emph{The square of the output term}, of order $b^4$. It is always positive. Linear and ReLU-like networks have nothing else, which is why they always give a continuous transition with mean-field exponents.
  \item \emph{The overall nonlinearity of the network.} The other corrections of order $b^{2+2j/K}$ in \eqref{eq:full-expansion} given by the Taylor expansion of nonlinear activations.  

\end{itemize}

 Let $j_*$ be the first order at which $C_j$ is nonzero. With $t=\gc-\gamma$ the minimized loss is then
\begin{equation}
  \cL(b)=\E[y^2]-t\,b^2+C_*\,b^{\,2+2j_*/K}+\cdots .
  \label{eq:loss-first-correction}
\end{equation}

The classification then boils down to the sign of the coefficient $C_*$, which in general can depend on the data (see also \citep{Biehl:1998,Oostwal:2021,Citton:2025,Afanah:2026}):
\begin{itemize}[leftmargin=1.4em,itemsep=1pt]
  \item If $C_*>0$, the correction halts the growth of the weights, and they switch on continuously below $\gc$. The transition is continuous, with the Landau form $-t\,b^2+C_*b^{2p}$, $p=1+j_*/K$, and the exponents of \cref{sec:otherforms}. It takes the standard quartic Landau form when $j_*=K$.
  \item If $C_*<0$, the correction lowers the loss further as the weights grow. A nonzero configuration beats the zero-weight network already at $\gc$, and the weights jump: the transition is first order.
\end{itemize}
As an example, consider a network with one hidden unit and $L_2$ weight decay ($K=q=2$), which makes the coefficients explicit. Its weights are a row vector $W_1$ and a number $W_2$, and at the balanced minimum $\normF{W_1}=|W_2|$. With $\phi(s)=a_1s+a_2s^2+a_3s^3+\cdots$ we therefore write
\begin{equation}
  f_W(x)=W_2\,\phi(W_1x),\qquad W_1=\frac{b}{\sqrt2}\,u^\top,\qquad W_2=\sigma\frac{b}{\sqrt2},\qquad \normtwo{u}=1,\quad \sigma=\pm1,
  \label{eq:one-unit-param}
\end{equation}
so that the regularization term is $\gamma(\normF{W_1}^2+W_2^2)=\gamma b^2$, and the shape is the direction $u$ together with the sign $\sigma$. Expanding in $b$,
\begin{equation}
  \cL_\gamma=\E[y^2]+C_2\,b^2+C_3\,b^3+C_4\,b^4+O(b^5),
  \label{eq:one-unit-loss}
\end{equation}
  where the coefficients depend on the statistical properties of the  dataset:

\begin{equation}
  C_2=\gamma-\sigma a_1\,u^\top c,\qquad
  C_3=-\frac{\sigma a_2}{\sqrt2}\,\E\big[y\,(u^\top x)^2\big],\qquad
  C_4=\frac{a_1^2}{4}\,u^\top\Sigma u-\frac{\sigma a_3}{2}\,\E\big[y\,(u^\top x)^3\big].
  \label{eq:one-unit-coefficients}
\end{equation}
The optimal direction is $u=e$ with $\sigma=1$, where $e=c/\normtwo{c}$ is the unit vector along $c=\E[xy]$; this gives $\gc=a_1\normtwo{c}$. The sign flip $(u,\sigma)\to(-u,-\sigma)$ leaves $C_2$ and $C_4$ unchanged and reverses $C_3$. Consider the following few explicit cases:

\begin{enumerate}[leftmargin=1.4em,itemsep=3pt]
  \item \textbf{Linear and ReLU networks, any depth.} In this case, $a_2= a_3 =0$ and hence we just obtain the standard quartic Landau form.

  \item \textbf{One $\tanh$ layer.} It is an odd activation and hence $a_2=0$ which implies that $C_3$ vanishes. Hence at leading order we again obtain the standard  quartic Landau form. 

    \item \textbf{GELU.} Since $\GELU(s)=\tfrac12s+\tfrac{1}{\sqrt{2\pi}}s^2+O(s^4)$, for one hidden layer the coefficient
  \begin{equation}
    C_3=-\frac{\sigma}{2\sqrt{\pi}}\,\E\big[y\,(e^\top x)^2\big]
    \label{eq:gelu-cubic}
  \end{equation}
  is nonzero. Reversing the sign of both weights reverses $C_3$ without changing the other terms, so the network can always make it negative. The transition is therefore first order unless the data is special and forces $\E[y(e^\top x)^2]$ to vanish.
  % \JC{This is the usual effect of a cubic term in Landau theory, which makes the transition first order \citep{Chaikin:1995}.}
\end{enumerate}

Deeper networks work out the same. We give two illustrative examples, one of which we also verify numerically in \cref{sec:numerical-exponents}.
\begin{enumerate}
    \item \textbf{Two $\tanh$ layers ($K=q=3$).} The first non-linear correction appears at order $b^{10/3}$, before $b^4$. Its coefficient is positive for typical data, so the transition is continuous but not of the standard second order form. As we will see in \cref{sec:otherforms} this leads to interesting critical exponents.  

      \item \textbf{$\tanh$ followed by GELU ($K=q=3$).} Deeper layers contribute nonlinearities in the Taylor expansion at higher orders. The quadratic part of the GELU function in the second layer therefore first contributes at the same order, $b^{10/3}$, as the cubic part of the $\tanh$ in the first layer. The coefficient of $b^{10/3}$ is their difference, so the transition is continuous, with the exponents of the previous example, when the $\tanh$ term is larger, and first order when the GELU term is. The order of the layers matters: with GELU in the first layer its first nonlinearity appears at $b^{8/3}$, and the transition is discontinuous always. \end{enumerate}

To summarise what we have seen in this section, the cleanest argument pertains to deep networks that are either linear or overall homogeneous nonlinear: in these cases we see that the loss function attains a polynomial expansion in the order parameter $b$ that is identical to the Landau form of the free energy. We showed that one can appropriately tune the strength of the regularizer, that is the power $q$, with respect to the depth of the linear network $K$ (or the degree of homogeneity $H_D$), such as either a discontinuous phase transition takes place at the onset of learning, or a continuous one, of exactly second order. It will become clearer in the following section why second order transitions are special to physicists. 

In all other cases, that is nonlinear networks that are not made up of homogeneous activations, one can instead look at the neighborhood of very small weights and make analogous statements there. This time we can only claim things \emph{locally}, and not about the global behavior of the minimized loss function, since a potential minimum at large weights can simply take over and make everything a discontinuous transition. Nevertheless, in our experience, realistic datasets tend to uphold our local classification even beyond this regime.

This classification will become important when we attempt to test the validity of our framework numerically, in Sections \ref{sec:numerical-exponents} and \ref{sec:init}. There, the networks whose critical exponents we can define and measure, or whose initialization can be optimized, will precisely be the ones that admit a continuous phase transition, as classified in this section.

\section{Critical exponents}
\label{sec:critical}

In the previous sections, we showed that the training loss of deep linear networks and certain non-linear ones can be expressed in the standard Landau form when the degree of the regularizer is matched to the network depth, namely $q=K$ (see \eqref{eq:radial} and \eqref{eq:homogeneous-loss}).

In statistical physics, Landau theory predicts how physical quantities behave as a system approaches a critical temperature and undergoes a phase transition. Near such a transition, many observables exhibit power law scaling, which defines their critical exponents. As explained in \cref{tab:dictionary} , the regularization strength $\gamma$ plays for us a role analogous to temperature, and we investigate how the minimized training loss and the network weights scale as $\gamma$ approaches its critical value $\gamma_c$. We first introduce the relevant critical exponents, then compute their values using the Landau description developed above. Finally, we discuss scaling relations that can hold more generally, beyond the standard quartic Landau theory.

\subsection{Critical exponents in physics}
\label{sec:exponent-definitions}

 Several critical exponents appear very often in physics, but here we focus on four of them, which we define briefly for the unfamiliar reader. 

\paragraph{Order parameter exponent $\beta$.}
The exponent $\beta$ describes how the order parameter grows with temperature as the system enters the nontrivial phase:
\begin{equation}
    b(t)\sim (t-t_c)^\beta,
    \qquad t\to t_c^+.
    \label{eq:beta-definition}
\end{equation}
 A larger value of $\beta$ means that the order parameter vanishes more rapidly as the critical point is approached.

\paragraph{Susceptibility exponent $\gamma_\chi$.}
Susceptibility measures how strongly a system responds to an external field $h$:
\begin{equation}
    \chi(t)=
    \left.\frac{\partial b(t,h)}{\partial h}\right|_{h\to0}
    \sim |t-t_c|^{-\gamma_\chi}.
    \label{eq:chi-definition}
\end{equation}
A divergent susceptibility indicates that the system becomes increasingly sensitive to the source as the transition is approached. 

\paragraph{Critical response exponent $\delta$.}
Exactly at the critical point, where $t=t_c$, the order parameter responds nonlinearly to the applied field:
\begin{equation}
    b(t_c,h)\sim h^{1/\delta},
    \qquad h\to0.
    \label{eq:delta-definition}
\end{equation}
The exponent $\delta$ therefore describes the response precisely at criticality, where the restoring quadratic term in the Landau potential vanishes.

\paragraph{Specific heat exponent $\alpha$.}
The exponent $\alpha$ characterizes the singular behaviour of the minimized free energy (analog of our loss function)
\begin{equation}
    \mathcal{F}_{\min}^{\mathrm{sing}}
    \sim |t-t_c|^{2-\alpha},
    \label{eq:alpha-definition}
\end{equation}
where the singular part is obtained after subtracting any regular, analytic contribution. Unlike the other exponents, $\alpha$ does not depend on the choice of order parameter.

The value of $\alpha$ is related to the order of the transition in the Ehrenfest classification. For example, $\alpha=0$ in the usual quartic Landau theory corresponds to a finite discontinuity in the second derivative of the free energy - hence a second order phase transition. Other values of $\alpha$ can produce different singularities, including continuous transitions in which the second derivative remains continuous but higher derivatives become singular.

\subsection{Mean-field exponents in neural networks}
\label{sec:mean-field}

We now compute these exponents for the quartic Landau form. For deep linear networks with $q=K$, after minimizing over the direction of the effective weight vector, the loss becomes \eqref{eq:quartic-with-b6}
\begin{equation}
    \cL(b)=\E[y^2]-Kt\,b^2+A_e\,b^4+O(b^6),
    \label{eq:landau-critical}
\end{equation}
where $A_e = \frac{c^\top \Sigma c }{\normtwo{c}^2}$ and $t= \gamma_c - \gamma $.

To measure the response of $b$, we introduce a small external source $h$ through a term $-h\,b$. This is analogous to coupling a magnetic field to the magnetization. However, unlike the magnetic case, $b$ is a nonnegative magnitude and there is no corresponding $b\to-b$ symmetry to break. The source is introduced only as a probe of the response and is not part of the original regularizer.

Minimizing $\cL(b)-h\,b$ gives the equation of state, to leading order,
\begin{equation}
    -2Kt\,b+4A_e\,b^3=h.
    \label{eq:eos}
\end{equation}

We can now obtain the critical exponents directly.

At $h=0$, the minimizing solution is $b_*=0$ for $t\le0$. For $t>0$, the nonzero solution satisfies
\begin{equation}
    b_*^2=\frac{K}{2A_e}t+O(t^2).
\end{equation}
Thus, the order parameter vanishes as $b_*\sim t^{1/2}$, giving the mean-field exponent $\beta=1/2$.

At the critical point $t=0$, the quadratic term vanishes and the response is determined by the quartic term
\begin{equation}
    4A_e b^3=h.
\end{equation}
Consequently, $b\sim h^{1/3}$ and $\delta=3$. Physically, this nonlinear response arises because the leading restoring force at criticality is cubic in the order parameter.

Differentiating the equation of state with respect to $h$ gives
\begin{equation}
    \chi=
    \frac{1}{-2Kt+12A_e b^2}.
\end{equation}
Taking $h\to0^+$, we obtain
\begin{equation}
    \chi=
    \begin{cases}
        \dfrac{1}{2K|t|}, & t<0,\\[6pt]
        \dfrac{1}{4Kt}, & t>0.
    \end{cases}
    \label{eq:chi-amplitudes}
\end{equation}
The susceptibility diverges as $|t|^{-1}$ on both sides of the transition, giving $\gamma_\chi=1$. The divergence reflects the fact that the loss becomes increasingly flat in the order-parameter direction as the critical point is approached. The ratio of the susceptibility amplitudes on the two sides is 2, independently of the data and depth. 

Finally, substituting the minimizing value of $b$ into the Landau potential gives, up to $O(t^3)$,
\begin{equation}
  \cL_{\min}=
  \begin{cases}
    \E[y^2]-\dfrac{K^2}{4A_e}\,t^2+O(t^3), & t>0,\\[6pt]
    \E[y^2], & t\le0.
  \end{cases}
  \label{eq:Lmin-t}
\end{equation}
The first derivative of the minimized loss with respect to $\gamma$ is continuous at $\gamma_c$, vanishing on both sides. However, the second derivative has a finite jump at the critical point, and therefore $\alpha=0$, (which means the transition is second order in the Ehrenfest classification).

For networks with positively homogeneous activations at $q=H_D$, the same calculation applies with $Kt$ replaced by $t$ and $A_e$ replaced by $S_*$ \footnote{We remind the reader that $S_*$ is the value of the coefficient $S_V=\E[f_V(x)^2]$ in \eqref{eq:homogeneous-loss}, after minimizing over the shape of weight matrices, $V$.}. Hence their mean-field critical exponents are unchanged:
\begin{equation}
    \alpha=0,\qquad
    \beta=\frac12,\qquad
    \gamma_\chi=1,\qquad
    \delta=3. 
    \end{equation}
These exponents are independent of the network depth and the detailed data distribution within the assumptions of the quartic theory. The coefficients of the Landau potential depend on these details, but the powers governing the critical behaviour do not. This irrelevance of microscopic details is the central idea of universality in the theory of phase transitions.

% \paragraph{Choice of order parameter.}

% The critical exponent associated with an observable depends on which quantity is measured. For a deep linear network, the effective weight vector and the individual layer norms scale as
% \begin{equation}
%     \normtwo{v_\gamma}\sim t,
%     \qquad
%     \normF{W_\ell}\sim t^{1/K},
%     \qquad
%     b\sim t^{1/2}.
%     \label{eq:observables}
% \end{equation}
% For homogeneous networks, the overall weight scale instead satisfies $\rho\sim t^{1/H_D}$, with individual layer norms proportional to $\rho$ for nonvanishing normalized factors.

% These observables all vanish at the same critical point $t_c=0\;(\g=\gc)$, but with different powers. Thus, the existence and order of the transition are independent of the choice of order parameter, whereas the exponent $\beta$ depends on that choice. The response exponents $\delta$ and $\gamma_\chi$ also depend on how the corresponding source is coupled. In contrast, $\alpha$ is determined by the minimized training loss itself and remains unchanged.

% In particular, the source $h$ must couple linearly to the chosen order parameter $b$. Perturbing the data, for example by changing $c=\E[xy]$, instead couples to $b^2$ and shifts the effective distance $t$ from criticality. Such a perturbation does not measure the susceptibility defined above. In \cref{sec:num_results}, we therefore introduce the term $-h\,b$ directly into the training objective, with $b$ computed from the network weights.

\subsection{Other Landau forms}
\label{sec:otherforms}

The standard quartic theory is not the only possible Landau description \citep{chakravarty_jain_2021}. For instance, a Landau form with a term $b^{2D+2}$, whose power grows with the depth $D$, together with a first-order transition driven by regularization, also appears in an effective theory of collective learning \citep{ArolaFernandez:2024collective}. Depending on the network architecture and activation functions, the first stabilizing term in the effective loss can have a power different from $4$. Consider a loss, which, after minimizing over the weight shapes $V$, takes the form
\begin{equation}
  \cL_\gamma(b,h)=\E[y^2]-t\,b^2+B\,b^{2p}-h\,b,
  \label{eq:landau-p}
\end{equation}

for any $p>1$, and where $B>0$, such that this term stabilizes the potential.

At zero source $h$, minimizing the loss gives
\begin{equation}
    b_*^{2(p-1)}=\frac{t}{pB},
    \qquad t>0.
\end{equation}
Hence the order parameter scales as
\begin{equation}
    b_*\sim t^{1/[2(p-1)]}.
\end{equation}
Substituting this solution back into the loss, we find
\begin{equation}
    \cL_{\min}-\E[y^2]
    \sim -t^{p/(p-1)}.
\end{equation}
The remaining exponents follow by introducing the source $h$ and differentiating the corresponding equation of state. Together, we obtain
\begin{equation}
  \alpha=\frac{p-2}{p-1},\qquad
  \beta=\frac{1}{2(p-1)},\qquad
  \gamma_\chi=1,\qquad
  \delta=2p-1.
  \label{eq:two-power-main}
\end{equation}

The usual quartic theory corresponds to $p=2$. Other values of $p$ give different critical exponents and can change the singularity in the minimized loss. In particular, a continuous transition need not be second order in the Ehrenfest sense: the order parameter may vanish continuously even when the second derivative of the minimized loss does not have a finite discontinuity. A few examples are summarized in \cref{tab:exponents}.

\begin{table}[h]
\centering
\small
\renewcommand{\arraystretch}{1.5}
\setlength{\tabcolsep}{6pt}
\begin{tabular}{@{}lcccc >{\raggedright\arraybackslash}p{5cm}@{}}
\toprule
\; & $\alpha$ & $\beta$ & $\gamma_\chi$ & $\delta$
    & \quad Realized by \\
\midrule
general $p$
  & $\dfrac{p-2}{p-1}$ & $\dfrac{1}{2(p-1)}$
  & $1$ & $2p-1$ & \; \\[4pt]
$p=2$
  & $0$ & $\tfrac12$ & $1$ & $3$
  & linear or homogeneous networks,
     \newline $\tanh$ with $K=2$ \\
$p=1+\dfrac{2}{K}$
  & $1-\tfrac K2$ & $\tfrac K4$ & $1$ & $1+\tfrac4K$
  & odd analytic activations, $K\ge3$ \\
$p=3$
  & $\tfrac12$ & $\tfrac14$ & $1$ & $5$
  &  tricritical \\
\bottomrule
\end{tabular}
\caption{Critical exponents of the Landau form
\eqref{eq:landau-p} for different stabilizing powers $2p$.}
\label{tab:exponents}
\end{table}

\subsection{Scaling relations}
\label{sec:relations}

The preceding calculations determine the values of the so called ``mean-field'' critical exponents by explicitly minimizing an effective Landau form of the loss. A remarkable fact in statistical physics is that certain \emph{scaling relations} between these exponents are robust even away from the mean-field regime. For the standard quartic theory, the most common scaling relations are

\begin{equation}
  \alpha+2\beta+\gamma_\chi=2,\qquad
  \gamma_\chi=\beta(\delta-1),\qquad
  \alpha+\beta(1+\delta)=2,
  \label{eq:scaling-relations}
\end{equation}

which are respectively called the Rushbrooke, Widom and Griffiths
relations (notice that only two of these are independent). In physics these relations are universal: even though the specific values of the critical exponents can vary for systems in different universality classes, the relations are still satisfied. 

In our case, using a neural network in the place of a physical system, we cannot classify these rigorously into different ``universality classes''. However, we note that the $p$-dependent exponents \eqref{eq:two-power-main} that were derived from the generalized Landau minimized loss in \eqref{eq:landau-p} also appear to satisfy these scaling relations for any value of $p>1$.

This happens because the four exponents describe
different aspects of the same function, rather than four
independent quantities. The key property linking them is homogeneity: changing the
distance to the transition can be compensated by rescaling
the order parameter and the source. For our Landau loss,
substituting $b=|t|^{1/[2(p-1)]}\;\tilde{b}$ gives
\begin{equation}
\cL_\gamma-\E[y^2]=|t|^{p/(p-1)}
\left[
-\operatorname{sgn}(t)\,\tilde{b}^2+B\,\tilde{b}^{2p}
-\frac{h}{|t|^{\Delta}}\,\tilde{b}
\right],
\end{equation}

with $\Delta = (2p-1)/(2p-2)$. At zero source $h$, the expression in brackets is independent of
$|t|$, so minimizing over $\tilde{b}$ gives
$\cL\propto |t|^{p/(p-1)}$.
The source enters only through the ratio
$h/|t|^{\Delta}$, so each derivative with respect
to $h$ contributes a factor $|t|^{-\Delta}$.
Since the order parameter and susceptibility are obtained
by differentiating the minimized loss, they inherit  these factors and their scaling cannot
vary independently. This common structure yields the scaling
relations for every $p>1$, as detailed in Appendix \ref{app:homogeneity}.
It is an explicit realization of the homogeneity hypothesis underlying
the standard scaling theory of critical phenomena \cite{kardar_book}. 

All these Landau forms are still mean-field theories, since the loss is minimized exactly and nothing plays the role of fluctuations. What we show is therefore that the relations hold beyond the quartic form. Whether they also hold beyond mean field theory in trained networks is an open question (see Discussion).

%==================================================
% Requires amsmath, amssymb, booktabs, and graphicx.
% Include appendix_numerical_protocol.tex with the paper's appendices.
\section{Numerical critical exponents}
\label{sec:numerical-exponents}

We test the predicted critical exponents of our framework by minimizing the training loss on three datasets: California Housing~\cite{pace1997}, Superconductivity~\cite{hamidieh2018data}, and synthetic Gaussian inputs \footnote{Synthetic targets follow a unit-norm linear teacher with independent Gaussian
noise of standard deviation $0.1$}. The only pre-processing we perform on the datasets is standardization  of the input and target features. In what follows, we present results for linear and ReLU
networks with $K=3$, and $\tanh$ networks with $K=2,3,4$ (with the stated activation function applied to each hidden layer).

In all cases, we choose the regularizer power $q=K$ such that we are in the regime of continuous phase transitions, and we couple the loss to a source field $h$ where needed:

\begin{equation}
\mathcal L_{\gamma,h}(W)
=\E [\bigl(f_W(x_i)-y_i\bigr)^2]+\gamma\sum_{\ell=1}^K\|W_\ell\|_F^K -hb.
\label{eq:numerical-objective}
\end{equation}

Defining $W_\ell=b^{2/K}V_\ell$, with $\sum_\ell||V_\ell\|^K_F=1$, we first optimize over $V_\ell$, which leaves us with an effective loss as a function of $b$ and the regularizing term scaling as $\gamma\; b^2$, as needed for the Landau picture.  We use this form to measure the critical exponents defined in \cref{sec:critical}, and obtain each exponent from its
own log--log fit without inputting any assumptions of their scaling relations a priori.

\subsection{{Numerical details}}
We minimize the loss on the full dataset in double precision using LBFGS, optimizing $\log b$ and the normalized weight directions together. Each sweep uses several starting configurations. As we vary $\gamma$ or $h$, we also use the amplitude and weight directions from the preceding point to initialize the next solve. For linear and $\tanh$ networks, the stability of the zero-weight solution gives $\gamma_c=2\|c\|_2/K$ exactly. For ReLU, we estimate $\gamma_c$ by maximizing $2M_V$ over the normalized weight directions from several starts.

We begin with eight logarithmically spaced points in each of the intervals $t\in[10^{-4},10^{-2}]$ at zero field and $h/\gamma_c\in[10^{-9},10^{-5}]$ at $\gamma=\gamma_c$. We fit the six points closest to the transition, then move the fitting window inward by dividing all six coordinates by four. We check how the fitted exponents vary across successive windows and overlapping subsets of each window. For the susceptibility, we extrapolate from positive fields to zero field and repeat the calculation with the fields halved. As we refine the fits, we tighten the solver tolerances and increase the iteration cap from 800 in the initial sweep to 3200 in the final confirmation on the same window.

We report the confirmed finite-window fit. Its sensitivity range includes variation across fitting windows, stricter optimization, and smaller response fields. For ReLU, it also includes the effect of varying the estimated critical point. When the changes between successive fits decay consistently, we include extrapolations toward the critical limit in the range.

\subsection{Measurement results}
In Table \ref{tab:numerical-exponents} we summarize 15 cases that pass the stated checks. Unsurprisingly, Linear, ReLU, and $K=2$ $\tanh$
networks exhibit quartic Landau exponents. The deeper $\tanh$ networks also
show the predicted change to $\beta=3/4$, $\delta=7/3$ at $K=3$ and
$\beta=1$, $\delta=2$ at $K=4$, on all three datasets.

\begin{table}[h!]
\centering
\small
\setlength{\tabcolsep}{7pt}
\renewcommand{\arraystretch}{1.12}
\begin{tabular}{@{}lcccc@{}}
\toprule
\textbf{Model \& dataset} & $\alpha$ & $\beta$ & $\gamma_\chi$ & $\delta$ \\
\midrule
Linear, $K=3$
& $0$ & $\tfrac12$ & $1$ & $3$ \\[2pt]
\quad \textit{California Housing}
& $0.0000^\dagger$ & $0.5000^\dagger$
& $1.0000^\dagger$ & $3.0000^\dagger$ \\
\quad \textit{Superconductivity}
& $0.0000^\dagger$ & $0.5000^\dagger$
& $1.0000^\dagger$ & $3.0000^\dagger$ \\
\quad \textit{Synthetic Gaussian}
& $0.0000^\dagger$ & $0.5000^\dagger$
& $1.0000^\dagger$ & $3.0000^\dagger$ \\
\midrule
ReLU, $K=3$
& $0$ & $\tfrac12$ & $1$ & $3$ \\[2pt]
\quad \textit{California Housing}
& $0.0000^\dagger$ & $0.5000^\dagger$
& $1.0000^\dagger$ & $3.0000(5)$ \\
\quad \textit{Superconductivity}
& $0.0000^\dagger$ & $0.5000^\dagger$
& $1.0000^\dagger$ & $3.0000^\dagger$ \\
\quad \textit{Synthetic Gaussian}
& $0.0000^\dagger$ & $0.5000^\dagger$
& $1.0000^\dagger$ & $3.0000^\dagger$ \\
\midrule
\textbf{$\tanh$, $K=2$}
& $0$ & $\tfrac12$ & $1$ & $3$ \\[2pt]
\quad \textit{California Housing}
& $0.0000^\dagger$ & $0.5000^\dagger$
& $1.0000^\dagger$ & $3.0000^\dagger$ \\
\quad \textit{Superconductivity}
& $0.0000^\dagger$ & $0.5000^\dagger$
& $1.0000^\dagger$ & $3.0000^\dagger$ \\
\quad \textit{Synthetic Gaussian}
& $0.0000^\dagger$ & $0.5000^\dagger$
& $1.0000^\dagger$ & $3.0000^\dagger$ \\
\midrule
\textbf{$\tanh$, $K=3$}
& $-\tfrac12$ & $\tfrac34$ & $1$ & $\tfrac73$ \\[2pt]
\quad \textit{California Housing}
& $-0.4955(73)$ & $0.7473(43)$
& $1.0018(29)$ & $2.3363(31)$ \\
\quad \textit{Superconductivity}
& $-0.4976(38)$ & $0.7486(23)$
& $1.0009(22)$ & $2.3351(20)$ \\
\quad \textit{Synthetic Gaussian}
& $-0.4974(43)$ & $0.7484(26)$
& $1.0010(17)$ & $2.3359(27)$ \\
\midrule
\textbf{$\tanh$, $K=4$}
& $-1$ & $1$ & $1$ & $2$ \\[2pt]
\quad \textit{California Housing}
& $-0.9999(8)$ & $0.9999(6)$
& $1.0001(6)$ & $2.0001(2)$ \\
\quad \textit{Superconductivity}
& $-1.0000(2)$ & $1.0000^\dagger$
& $1.0000^\dagger$ & $2.0000^\dagger$ \\
\quad \textit{Synthetic Gaussian}
& $-0.9994(32)$ & $0.9996(21)$
& $1.0004(21)$ & $2.0002(5)$ \\
\bottomrule
\end{tabular}
\caption{Fitted critical exponents with numerical uncertainties. Parentheses give the numerical uncertainty
in the last quoted digits: $0.7473(43)$ means $0.7473\pm0.0043$. A dagger means it is smaller than 4 decimals. The ordinary prediction ($p=2$) applies to the linear, ReLU, and $K=2$ $\tanh$
cases. Displayed uncertainty ranges are
rounded to four decimal places. Note that for the first three rows the quartic approximation to the loss function is exact; the real non-trivial test is in the final three rows.}
\label{tab:numerical-exponents}
\end{table}

Several of the measured uncertainties appear strikingly small, even though we have pushed our analysis to include all possible errors. The reason is structural: since the same, entire dataset is used throughout each sweep, noise in the data changes the loss coefficients
but does not introduce statistical noise in our measurements.
Moreover, the leading power laws can describe the loss extremely
accurately over the fitted windows. In fact, for linear and ReLU networks, the loss contains only quadratic
and quartic powers of $b$ when the relative weights are held
fixed. Optimizing over the weight directions can introduce
higher order corrections into the effective loss, as in \eqref{eq:landau-critical}, but, when such
corrections are weak, the fitted exponents are highly reproducible
and their sensitivity ranges are correspondingly small.

The larger uncertainties seen for deep $\tanh$ networks reflect the
higher order corrections to the leading Landau approximation from nonlinearities. To test this, we calculate independently the higher order
coefficients from the datasets and repeat the
same minimization and exponent measurement analysis on the resulting corrected
Landau potentials. The predicted deviations agree with the
measured ones within $0.3\%$ for $\alpha$, $\beta$, and $\delta$,
and within $8\%$ for $\gamma_\chi$, across all three datasets
at $K=3,4$. The Gaussian $K=3$ case illustrates this agreement:
\[
\begin{array}{c@{\qquad}cc}
\hline
\text{Exponent}
& \text{Reported uncertainty}
& \text{Predicted uncertainty} \\
\alpha     & 0.00419039 & 0.00419054 \\
\beta      & 0.00250481 & 0.00250487 \\
\gamma_\chi& 0.00163239 & 0.00163253 \\
\delta     & 0.00264016 & 0.00264015 \\
\hline
\end{array}
\]

Thus, the dominant uncertainties are quantitatively explained by the
effect of higher order terms in the Landau loss function, while in the cases where those are theoretically less relevant, we find exact numerical confirmation to 5 decimal digits.

\begin{figure}[h!]
\centering
\includegraphics[width=\linewidth]{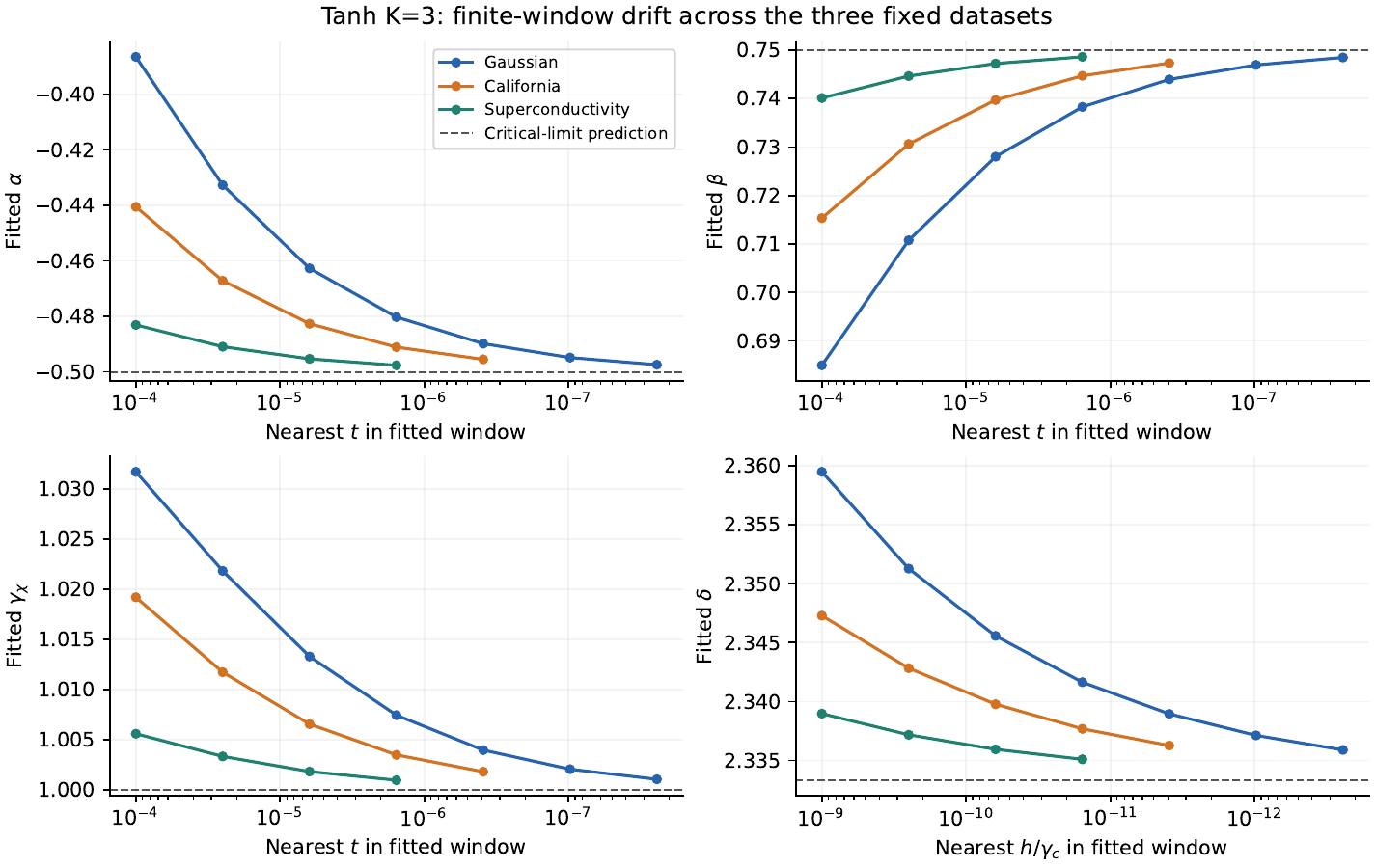}
\caption{Convergence of the fitted exponents for $K=3$
$\tanh$ networks. Each point represents a separate six-point
log--log fit. Successive windows move closer to criticality
by a factor of four, with the smallest fitted $t$ or
$h/\gamma_c$ decreasing to the right. Dashed lines indicate
the theoretical exponents, which are not imposed in the fits. (The number of points differs between datasets because
window refinement stops adaptively under the same convergence
criteria.)}
\label{fig:exponent-convergence}
\end{figure}

Across the studied datasets, the asymptotic exponents remain
consistent with the predictions for each architecture, while
the values of the critical point $\gamma_c$, the minimizing amplitude $b_*$ and the coefficients
depend on the data. Dataset structure therefore controls how
rapidly the asymptotic scaling becomes visible and how strongly the fits drift. We notice that structured real data can exhibit cleaner scaling than Gaussian data, as seen in Figure \ref{fig:exponent-convergence}. This might appear counter-intuitive, but the Landau form of the loss can explain why: since the coefficients of powers of $b$ are data-dependent, it appears that (for the cases studied here) real datasets have moments that suppress the relative corrections more strongly. 

Overall, we find that our critical exponent predictions, and hence the Landau form of the loss function, are quite faithful to numerical measurements. We find great agreement not only in the cases with linear or homogeneous activation functions, but also in the more involved nonlinear examples which are not as strongly guaranteed by the theory. This enhances our trust that the Landau framework can be a useful tool in analyzing the 
loss landscape
%training dynamics 
of deep neural networks.

%===============

\section{Landau initialization}
\label{sec:init}
% =====================================================================

In this section we put the theoretical framework developed
so far to practical use. For deep linear networks, we use
the mean-field solution directly, while for nonlinear
networks we investigate whether mean-field-informed
initializations improve training efficiency and predictive
performance. We start by reviewing standard training
methods and common initializations for neural networks,
and then introduce our prescription.

\subsection{Review: weight initialization}
\label{sec:standard-initialization}

Neural networks are typically trained using gradient-based
optimization methods, such as stochastic gradient descent
(SGD). Starting from an initial set of weights
$\{W_\ell^{(0)}\}$, the network parameters are updated
iteratively to minimize the training loss. For example,
under SGD, the weights at training step $s$ are updated
according to
\begin{equation}
\label{sgd}
W_\ell^{(s+1)}
=
W_\ell^{(s)}
-
\eta\,\nabla\mathcal{L}_\gamma(W^{(s)}),
\end{equation}
where $\eta$ is the learning rate and
$\nabla\mathcal{L}_\gamma$ denotes an estimate of
the gradient of the regularized training loss.

Before training begins, the weights must be assigned
initial values. This procedure is known as
\emph{weight initialization}. Although the weights
are subsequently updated during training, their
initial values can significantly influence the
optimization process. Moreover, since the loss is
generally nonconvex in the network parameters,
different initializations can lead to different
optimization trajectories and potentially different
trained solutions. Consequently, a good initialization
can improve training stability, convergence speed,
and the predictive performance achieved within
a fixed computational budget.

Several standard initialization schemes have been
developed to address these issues. Among the most
commonly used are Xavier \citep{glorot2010understanding},
He \citep{he2015delving}, and orthogonal
\citep{saxe2014exact} initialization. These methods
choose the initial weights using the network
architecture and, in some cases, the activation
function, without using the training data. Other
schemes include LSUV \citep{mishkin2016good},
which uses training inputs without requiring target
labels, and MetaInit and GradInit
\citep{dauphin2019metainit,zhu2021gradinit},
which use information from the training-loss
gradients. Data-dependent initializations go back further. \cite{Erdogmus:2005} set the initial weights of a multilayer perceptron by linear least squares, which is close in spirit to our linear construction, and \cite{Krahenbuhl:2016} rescale the layers of a convolutional network using the training data.\cref{tab:initializations} summarizes
the initialization methods used as benchmarks
in our experiments.

\begin{table}[h]
\centering
\small
\begin{tabularx}{\textwidth}{@{}p{2.7cm}X@{}}
\toprule
\textbf{Initialization} &
\textbf{Initialization rule and motivation} \\
\midrule

Xavier
& Weights are chosen randomly from a normal distribution $(W_\ell)_{ij}\sim
\mathcal{N}\!\left(
0,\frac{2}{d_{\ell-1}+d_\ell}
\right)$.
\\[7pt]

He
& Random weights but different variance used than Xavier to account for the effect
of ReLU activations $(W_\ell)_{ij}\sim
\mathcal{N}\!\left(
0,\frac{2}{d_{\ell-1}}
\right)$.
\\[7pt]

Orthogonal
& $W_\ell=g_\ell Q_\ell$, where $Q_\ell$ has
orthonormal rows or columns and $g_\ell$ is
an activation-dependent gain.
Designed to preserve signal norms along
suitable directions.
\\[7pt]

LSUV
& $W_\ell=s_\ell Q_\ell$, with $s_\ell$
adjusted using training inputs until
$\widehat{\mathrm{Var}}[
\phi_\ell(W_\ell z_{\ell-1})]\approx1$.
Uses unlabelled data to normalize layerwise
activation variances.
\\[7pt]

GradInit
& $W_\ell=a_\ell\widetilde W_\ell$,
where the scales $a_\ell$ are optimized
using the training loss and gradients
to improve an initial optimizer step,
subject to stability constraints.
\\
\bottomrule
\end{tabularx}
\caption{Overview of neural network initialization
methods used as benchmarks. Here $d_{\ell-1}$
and $d_\ell$ denote the input and output dimensions
of layer $\ell$, respectively. The LSUV and
GradInit rules describe data-dependent adjustment
procedures rather than fixed random-weight
distributions.}
\label{tab:initializations}
\end{table}

\paragraph{Motivation for mean-field initialization.}

The effective description developed in the previous
sections provides a theoretically motivated approach
to choosing the initial weights of a neural network\footnote{In the deep learning literature, mean-field theory at initialization usually refers to signal propagation through wide random networks \citep{Poole:2016,Schoenholz:2017} or to the scaling limit of wide two-layer networks \citep{Mei:2018}, and criticality refers to tuning the variances of the initial weights and biases \citep{Roberts:2022}. Here mean-field theory is the Landau theory of the trained network. Its critical point is the regularization strength $\gc$ at which the trained weights vanish, and the weights it predicts depend on the data through $\Sigma$ and $c$ and on $\gamma$.}. 
For deep linear networks, the mean-field (MF) solution
gives the global minimum of the regularized training
loss when the degree of the regularizer is matched
to the network depth, $q=K$. As shown in
\cref{sec:classification-all}, the solution can be
obtained directly from the empirical covariance
$\Sigma=\E[xx^\top]$ and input-target correlation
$c=\E[xy]$, computed using only the training dataset.
The corresponding weight matrices are balanced,
with equal Frobenius norms across layers. Such
balancing is closely related to the rescaling
symmetries of linear and homogeneous networks,
which have been studied previously
\citep{neyshabur2015pathsgd,du2018algorithmic}.
Exact solutions for regularized deep linear
networks were obtained in \citep{Ziyin:2022exact}. 
For linear networks, we directly construct
the weight matrices using the MF solution,
without requiring iterative gradient-based
optimization. We include the cost of computing
empirical moments and solving for the weights
when comparing with gradient-based training.

For nonlinear networks, the linear MF solution
is no longer an exact solution of the training
problem. Nevertheless, the analysis of homogeneous
nonlinear activations in
\cref{sec:homogeneous} shows that the
loss can still be expressed in Landau form
in terms of the overall magnitude of the
weight matrices, for fixed directions.
This suggests that the scales predicted by
the MF solution may remain useful even when
the optimal weight directions differ from
those of the corresponding linear network.
Motivated by this observation, we construct
initializations using MF-informed layer norms,
while allowing the directions of the weight
matrices to be either those obtained from
the linear MF solution or randomly chosen.
These initializations are subsequently used
as starting points for gradient-based
optimization of the nonlinear network.

We investigate whether these initializations improve training
efficiency and predictive performance compared
with conventional methods mentioned in
\cref{tab:initializations}.

\subsection{Experimental protocol}
\label{sec:landau-init-experimental-protocol}

We train bias-free networks on California Housing,
with eight input features. We split the dataset
into 10,000 training data points and 2,000 test
data points. The hidden width is 16 at depth one
and 8 in each layer at depth two. We standardize
the inputs and target using training statistics.
The main comparisons use zero dropout.

We optimize the training loss in
Eq.~\eqref{eq:objective1} using SGD as in
\eqref{sgd}. We train networks at depths one
and two. At depth one, the regularizer is
chosen as $L_2$ weight decay, and at depth
two we compare standard $L_2$ weight decay
with cubic regularization ($q=3$), which
gives the matched mean-field form of the
loss at this depth. We scan over the
learning rate $\eta$ and the regularization
strength, which we label by
$\kappa=\gamma/\gamma_c$, where
$\gamma_c=2\|c\|_2/K$ is the critical
regularization strength defined in
\eqref{eq:gamma-c}. For the depth-two
$L_2$ experiments, $\gamma_c$ is used
as a reference scale rather than as the
critical point of the quadratic-regularized
network. We restrict to small values of
$\kappa$, motivated by independent experiments
with separate training, validation, and test
sets, in which the validation MSE was minimized
at small values of $\kappa$, indicating that
weaker regularization was preferable for
good performance.

We compare various initializations using
the same maximum SGD-update budgets.
The SGD caps are 20,000 updates at depth
one and 15,000 at depth two. To compare
the time taken by various initializations,
we record total CPU elapsed time, including
initialization or direct solution, SGD,
and stopping checks.

\subsection{Linear networks}
\label{sec:landau-init-linear-results}

For linear networks, we construct the weight
matrices from the MF solution using the
factorization given in \eqref{eq:attaining},
corresponding to the minimizer of
\eqref{eq:effective-loss}. The solutions
are given by

\paragraph{Depth one: One hidden layer
($K=2$, $L_2$ regularization).}

The weight matrices are
\begin{align}
\label{ld1}
W_1 &= bz_1z^\top,\qquad
W_2 = bz_1^\top,\\
z &= (b^2\Sigma+\gamma I)^{-1}c,
\qquad \|z\|_2=1,
\end{align}
where $\Sigma=\E[xx^\top]$ and
$c=\E[xy]$ are computed using the
training data. Here $z_1$ is a unit
vector with entries
$(z_1)_j=r_j/\sqrt{d_1}$, where
$r_j\in\{-1,1\}$ and $d_1$ is the
hidden width.

\paragraph{Depth two: Two hidden layers
($K=3$, cubic regularization).}

In this case, we have
\begin{align}
\label{ld2}
W_1 &= b^{2/3}z_1z^\top,\qquad
W_2 = b^{2/3}z_2z_1^\top,\qquad
W_3 = b^{2/3}z_2^\top,\\
z &= \left(
b^2\Sigma+\tfrac{3}{2}\gamma I
\right)^{-1}c,
\qquad \|z\|_2=1.
\end{align}
Here both $z_1$ and $z_2$ are unit
vectors, with each entry of $z_\ell$
equal to $\pm1/\sqrt{d_\ell}$ for
$\ell=1,2$.

At depth two, we also compare cubic
regularization with standard $L_2$
weight decay. The MF solution given
above provides the initial weight
matrices for SGD with $L_2$
regularization.

\paragraph{Results.}

\begin{figure}[!htbp]
    \centering
    \includegraphics[
        width=\linewidth,
        height=0.32\textheight,
        keepaspectratio
    ]{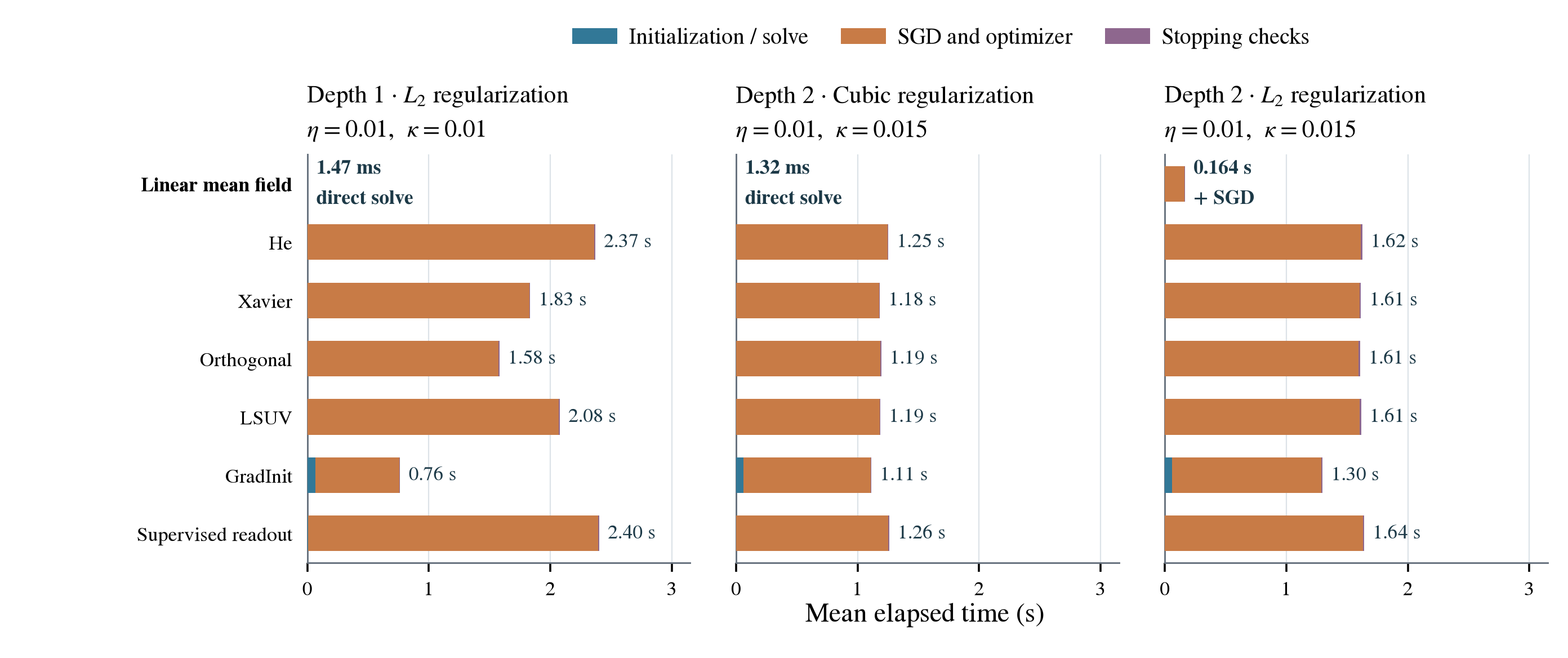}
    \caption{Mean elapsed time for the linear
    networks at $\eta=0.01$, with
    $\kappa=0.01$ at depth one and
    $\kappa=0.015$ at depth two.
    Bar segments give initialization
    or direct solution, SGD, and
    stopping-check costs. Total elapsed
    time is mentioned at the end of
    each bar.}
    \label{fig:landau-linear-elapsed-time}
\end{figure}

The direct mean-field solution
substantially reduces the time needed
to return a linear predictor.
As shown in
Fig.~\ref{fig:landau-linear-elapsed-time},
the direct solve takes $1.47$ ms
at depth one, compared with $0.762$ s
for GradInit followed by SGD, the
fastest alternative shown. This is a
$99.81\%$ reduction in mean elapsed
time. At depth two, the direct cubic
solution takes $1.32$ ms, compared
with $1.113$ s for GradInit followed
by SGD, a $99.88\%$ reduction.
For the exact solution, the reported
times include the cost of computing
the mean-field solution.

\begin{figure}[h]
    \centering
    \includegraphics[
        width=\linewidth,
        height=0.32\textheight,
        keepaspectratio
    ]{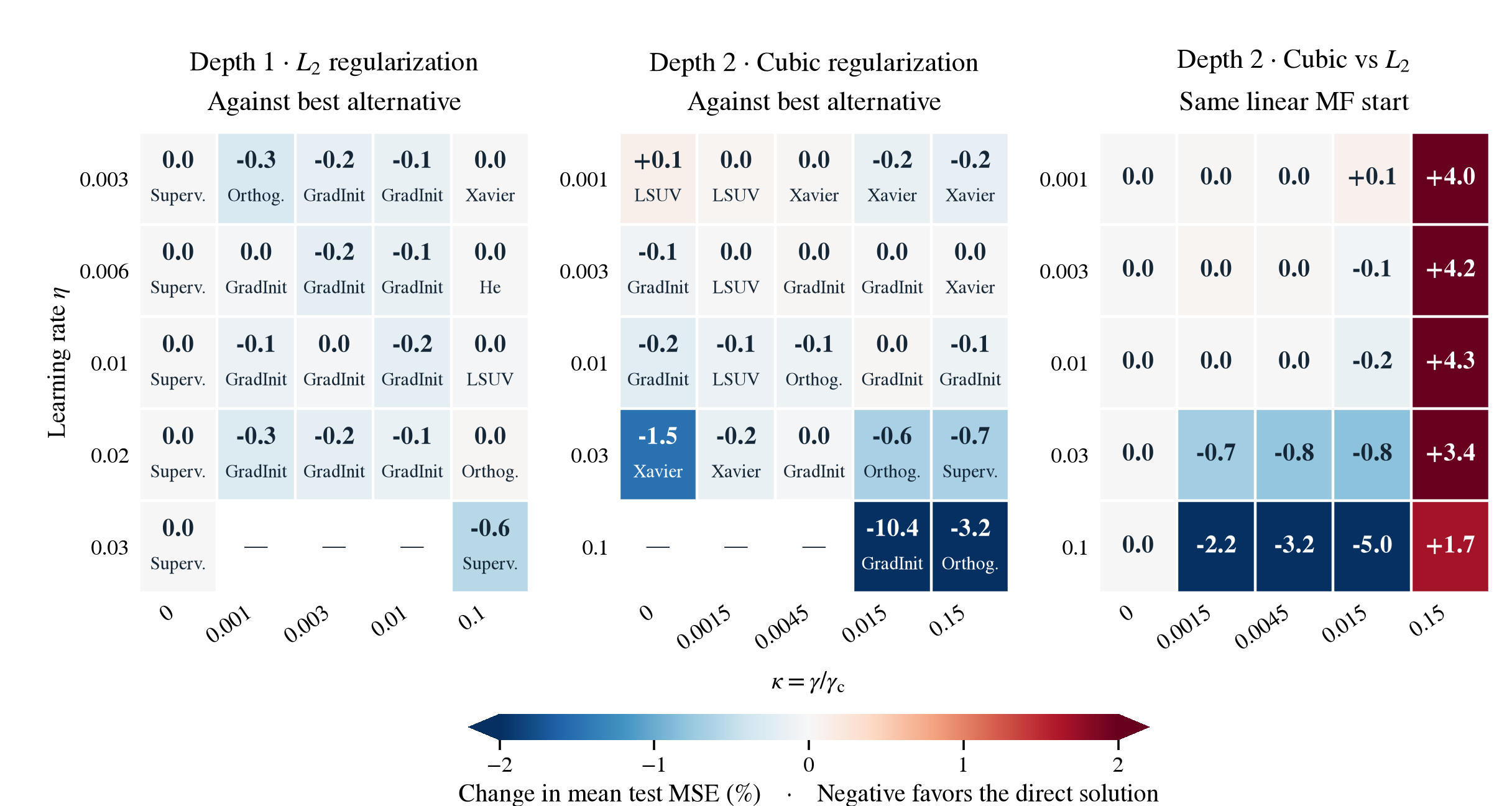}
    \caption{Comparison between mean test
    MSE for the direct linear mean-field
    solution and the next best alternative.
    The right panel compares the direct
    cubic solution with $L_2$ SGD starting
    from the same cubic weights.
    Negative values favor the direct solve.}
    \label{fig:landau-linear-test-mse}
\end{figure}

The linear heatmaps shown in
Fig.~\ref{fig:landau-linear-test-mse}
compare the direct mean-field solution
with the best alternative at each
learning rate and regularization strength.
The direct solution matches or gives
lower mean test MSE in 43 out of the
44 comparable cells\footnote{A dash
indicates that none of the alternative
methods produced a valid test MSE for
every run at that learning rate and
regularization strength.}.
At depth two, we also compare the test
MSE obtained by using cubic regularization
in the training loss versus $L_2$
regularization. At $\gamma=0$, the two
give identical test MSE.
For $0<\kappa\leq0.015$, their mean
test MSE differs by less than $1\%$
in 12 of the 15 cells. This close
agreement is consistent with both
penalties entering the training loss
proportionally to $\gamma$, so they
approach the same test loss as
$\gamma$ decreases. At the largest
tested value, $\kappa=0.15$, $L_2$
gives lower mean test MSE at all five
learning rates, with cubic test MSE
$1.7$--$4.3\%$ higher.

\subsection{ReLU networks}
\label{sec:landau-init-relu}

For ReLU networks, the analysis of
\cref{sec:homogeneous} shows that
the training loss can be minimized
analytically with respect to the
overall scale $\rho$ for fixed
normalized weight matrices
$V=(V_1,\ldots,V_K)$, as defined
in Eq.~\eqref{eq:rho-V}.
However, this does not determine
the globally optimal directions
of the nonlinear network, for instance, at depth one the optimal directions solve a convex program \citep{Pilanci:2020}.
We therefore use the linear MF
directions to determine an initial
ReLU scale and investigate whether
it remains useful when combined
with random weight directions.
All initialized weights are
subsequently optimized using SGD.

\paragraph{Depth one: One hidden layer
($K=q=2$).}

We retain the directions $z$ and
$z_1$ obtained from the linear MF
solution in Eq.~\eqref{ld1}.
To satisfy the normalization in
Eq.~\eqref{eq:rho-V}, we choose
\begin{equation}
V_1=\frac{z_1z^\top}{\sqrt{2}},
\qquad
V_2=\frac{z_1^\top}{\sqrt{2}}.
\end{equation}

For these fixed directions,
minimizing the ReLU training loss
with respect to $\rho$ gives
\begin{equation}
\rho_\star^2
=
\left[
\frac{\E[yf_V(x)]-\gamma/2}
{\E[f_V(x)^2]}
\right]_+,
\label{eq:relu-scale-depth1}
\end{equation}
where $[a]_+=\max\{a,0\}$ and
\begin{equation}
f_V(x)=
\frac{1}{2}z_1^\top
\operatorname{ReLU}(z_1z^\top x).
\end{equation}
If the denominator in \eqref{eq:relu-scale-depth1} vanishes, we set $\rho_\star =0$. 
To investigate the separate roles
of the initial scale and directions,
we consider two initialization schemes:

\begin{itemize}

\item \textbf{ReLU scale with linear MF directions.}
We retain the directions $z$ and $z_1$
obtained from the linear MF solution
and initialize the weight matrices as
$W_\ell=\rho_\star V_\ell$.
This preserves the balanced rank-one
structure of Eq.~\eqref{ld1}, but
the overall scale is determined by
minimizing the ReLU loss along the
prescribed directions rather than
the linear loss.

\item \textbf{ReLU scale with random directions.}
We retain the MF-based scale computed
above but replace the weight directions
with random ones. We use the same
underlying Gaussian draws as in He
and Xavier initialization. This allows
us to compare the effects of
initialization scale while keeping
the random directions comparable
to conventional methods\footnote{
Although the optimal ReLU amplitude
generally depends on the chosen
directions, reoptimizing it for random
directions frequently produces a
vanishing solution in our exploratory
comparisons, while nonzero solutions
offer little additional improvement.
We therefore use the scale obtained
from the MF-based construction without
reoptimizing it for each random
direction.}.

\end{itemize}

\paragraph{Depth two: Two hidden layers
($K=q=3$).}

At depth two, we use the directions
$z,z_1,z_2$ obtained from the
linear MF solution given in
Eq.~\eqref{ld2}. With the
normalization of
Eq.~\eqref{eq:rho-V}, these
correspond to
\begin{equation}
V_1=\frac{z_1z^\top}{3^{1/3}},
\qquad
V_2=\frac{z_2z_1^\top}{3^{1/3}},
\qquad
V_3=\frac{z_2^\top}{3^{1/3}}.
\end{equation}

For the cubic regularizer,
minimizing the training loss
along these fixed directions gives
\begin{equation}
\rho_\star^3
=
\left[
\frac{\E[yf_V(x)]-\gamma/2}
{\E[f_V(x)^2]}
\right]_+,
\label{eq:relu-scale-depth2}
\end{equation}
where
\begin{equation}
f_V(x)=\frac{1}{3}z_2^\top
\operatorname{ReLU}
\left(
z_2z_1^\top
\operatorname{ReLU}(z_1z^\top x)
\right).
\end{equation}
This determines the reference scale
$\rho_\star$ from the ReLU loss
along the linear MF directions.
Motivated by the depth-one results,
we use random Gaussian directions
at depth two and investigate the
additional role of layerwise balancing.
Because ReLU is positively homogeneous,
the transformation
\begin{equation}
(W_1,W_2,W_3)
\longmapsto
(W_1/r,rW_2,W_3)
\end{equation}
preserves the initial network prediction
for any $r>0$. However, it changes
the relative layer norms, regularization
penalty, and subsequent optimization
dynamics. We consider the following
two initializations:

\begin{itemize}

\item \textbf{Balanced scales (B).}
We initialize all three weight
matrices with the same Frobenius
norm, corresponding to $r=1$.

\item \textbf{Fixed-ratio scales (F).}
We use $r=\sqrt{2}$, which divides
$W_1$ by $\sqrt{2}$ and multiplies
$W_2$ by $\sqrt{2}$, leaving $W_3$
unchanged. This introduces 
an imbalance between the
two hidden layers \footnote{
This value was selected based on
a pilot run. A theoretical
motivation for this choice is left
for future work. Note also that $r=\sqrt2$ makes $W_2$ larger than $W_1$, roughly the upstream initialization of \citep{Kunin:2024}, which speeds up feature learning in nonlinear nets}.

\end{itemize}

At depth two, we also compare
the final test MSE obtained using
$L_2$ weight decay in training
versus the cubic regularizer.
For the $L_2$ runs, we retain
the initial scale obtained from
the cubic regularizer as the
starting point for SGD.

\paragraph{Results.}

We report the test MSE and total
elapsed time obtained using the
initializations described above.

\paragraph{Depth one.}

\begin{figure}[!htbp]
    \centering
    \includegraphics[
        width=\linewidth,
        height=0.34\textheight,
        keepaspectratio
    ]{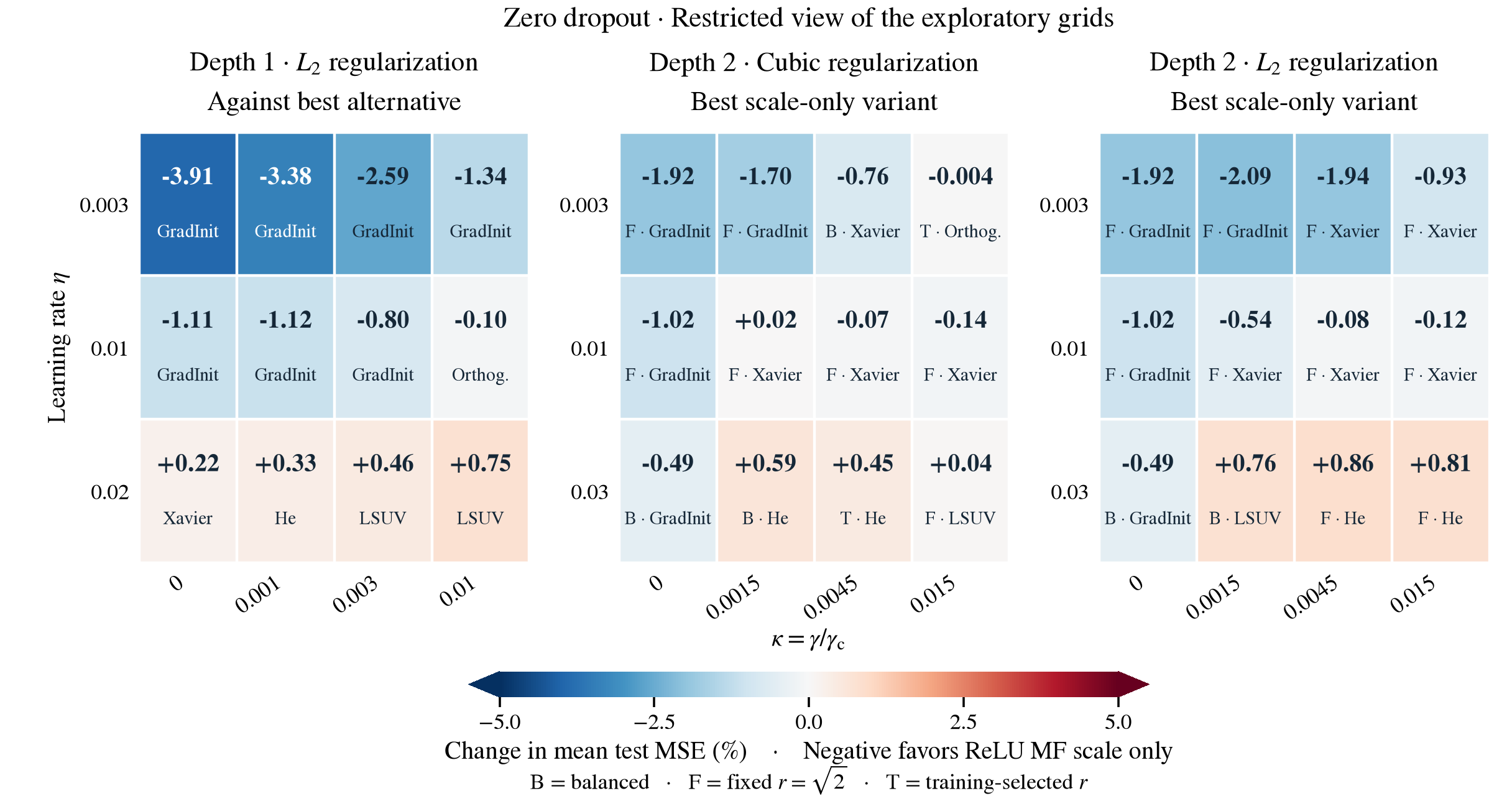}
    \caption{Percentage change in mean final
    test MSE for the best ReLU mean-field
    initialization relative to the best
    conventional initializer at the same
    learning rate and regularization ratio.
    Negative values favor the mean-field
    method. The panels show depth one
    with $L_2$ regularization, depth two
    with cubic regularization, and depth
    two with $L_2$ regularization, all
    at zero dropout. The labels identify
    the best mean-field variant and its
    conventional comparator:
    R denotes random Gaussian directions,
    B denotes balanced layer norms, and
    F denotes the fixed-ratio initialization.
    Each panel shows 12 settings from
    the exploratory grid.}
    \label{fig:landau-relu-final-mse}
\end{figure}

For the ReLU network with one
hidden layer and $L_2$
regularization, the ReLU mean-field
scale combined with random Gaussian
directions performs competitively
with conventional initialization
methods. As shown in
Fig.~\ref{fig:landau-relu-final-mse},
it achieves a lower mean test MSE
than the best conventional
initialization in eight of the
12 displayed settings. The
advantage is particularly apparent
at smaller learning rates.
At $\eta=0.003$, the reduction
in mean test MSE ranges from
$1.34\%$ to $3.91\%$, while
at $\eta=0.01$, the mean-field
initialization performs better
in all four settings, with
improvements of up to $1.12\%$.
At the larger learning rate
$\eta=0.02$, conventional
initializations perform slightly
better, but the mean-field
test MSE remains within $0.75\%$
of the best alternative.

\begin{figure}[h]
    \centering
    \includegraphics[
        width=\linewidth,
        height=0.48\textheight,
        keepaspectratio
    ]{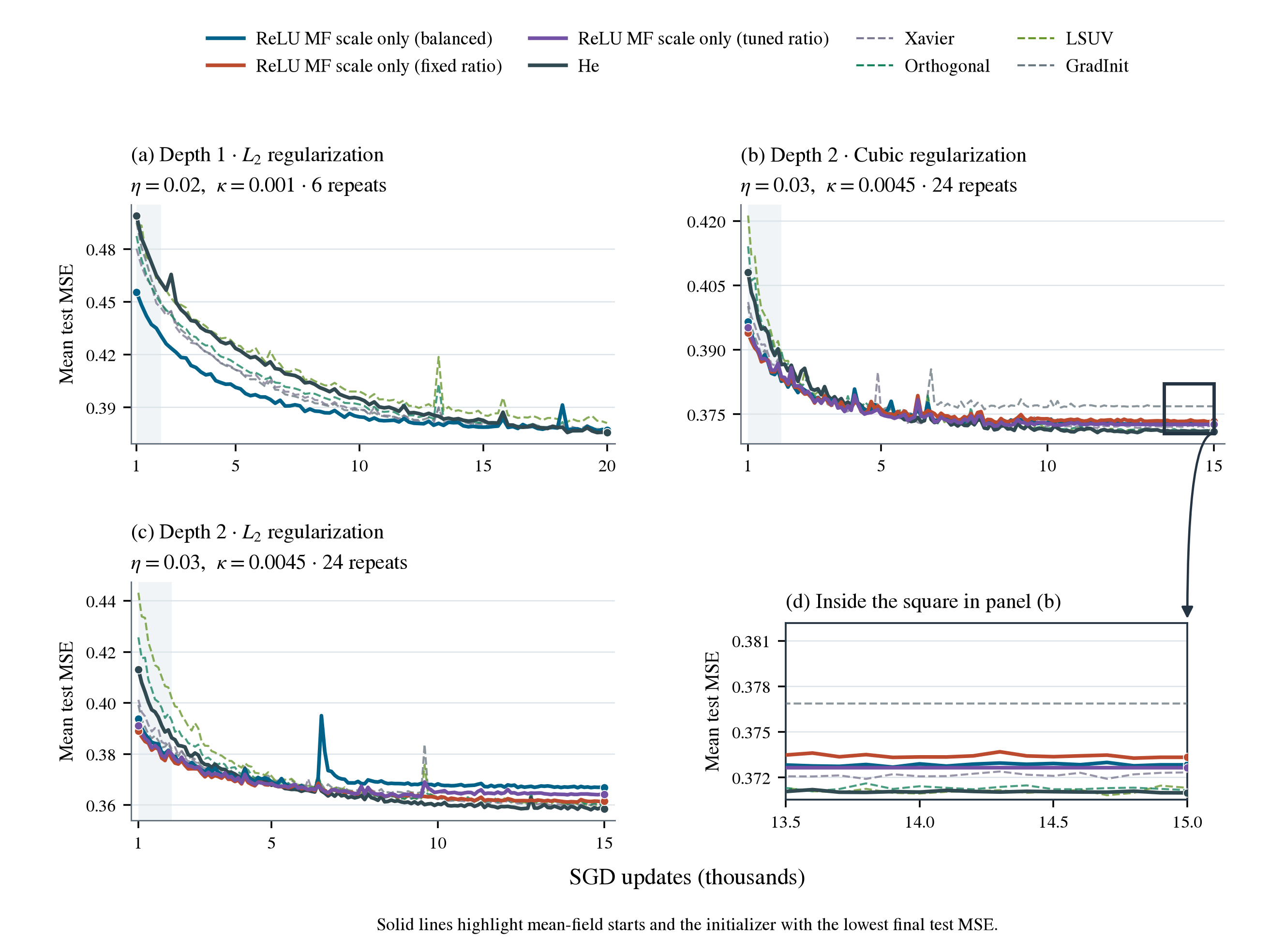}
    \caption{Mean test MSE versus SGD updates
    for ReLU networks. Panel (a) shows
    depth one with $L_2$ regularization
    at $(\eta,\kappa)=(0.02,0.001)$,
    averaged over six runs. Panels (b)
    and (c) compare cubic and $L_2$
    regularization at depth two,
    respectively, at
    $(\eta,\kappa)=(0.03,0.0045)$,
    using the same 24 split--seed pairs.
    Solid lines highlight the mean-field
    initializations and the conventional
    initializer with the lowest final
    test MSE. Panel (d) enlarges the
    marked region in panel (b).
    At each update budget, stopped runs
    contribute their returned predictors.}
    \label{fig:landau-relu-sgd-updates}
\end{figure}

The SGD learning curves in
Fig.~\ref{fig:landau-relu-sgd-updates}
show that the mean-field scale
can also provide an advantage
early in training, even when its
final test MSE is not the lowest.
At $(\eta,\kappa)=(0.02,0.001)$,
it achieves $8.7\%$ lower test MSE
than He initialization after
1,000 updates. Although He
eventually reaches a slightly
lower final error, the difference
is only $0.33\%$ after
20,000 updates.

\begin{figure}[h!]
    \centering
    \includegraphics[
        width=\linewidth,
        height=0.30\textheight,
        keepaspectratio
    ]{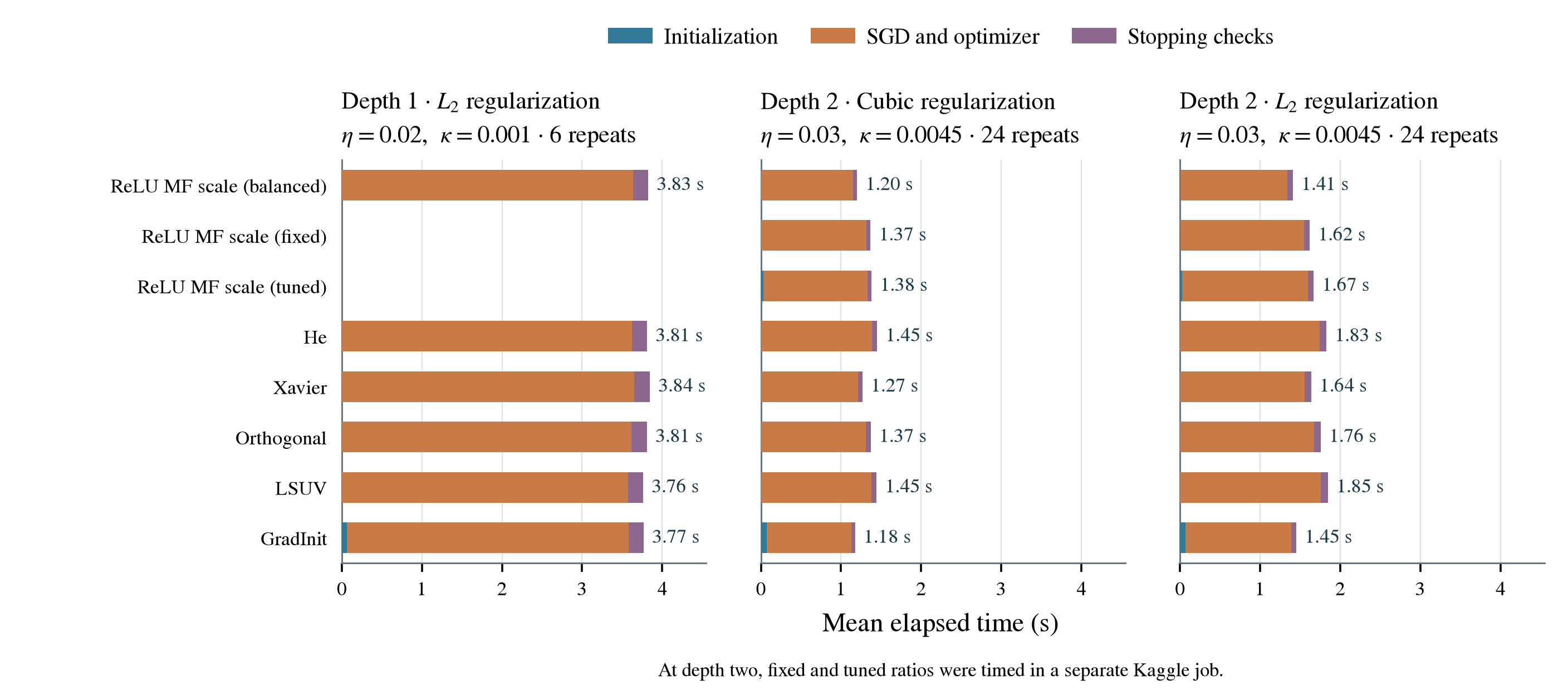}
    \caption{Mean total CPU elapsed time
    for the settings shown in
    Fig.~\ref{fig:landau-relu-sgd-updates}.
    The stacked bars separate initialization,
    SGD and optimizer, and stopping-check
    costs. Depth one uses six runs,
    while depth two uses 24 matched
    split--seed pairs. The depth-two
    fixed-ratio starts were timed
    in a separate Kaggle job.}
    \label{fig:landau-relu-total-time}
\end{figure}

The timing results in
Fig.~\ref{fig:landau-relu-total-time}
show that this early advantage
does not require substantially
greater computational cost.
The Gaussian-direction MF
initialization takes $3.83$\,s,
compared with $3.81$\,s for He
and $3.84$\,s for Xavier.


\paragraph{Depth two.}

For networks with two hidden layers,
we compare the balanced and fixed-ratio
mean-field scale initializations under
both cubic regularization and standard
$L_2$ weight decay. The best of these
two variants achieves lower mean final
test MSE than the best conventional
initialization in seven of the
12 displayed cubic settings and nine
of the 12 $L_2$ settings
(Fig.~\ref{fig:landau-relu-final-mse}).
The fixed-ratio initialization gives
the lower final mean test MSE of the
two mean-field variants in seven cubic
settings and ten $L_2$ settings.

As at depth one, the benefits are
more pronounced at smaller learning
rates. At $\eta=0.003$, the largest
reductions in mean test MSE are
$1.92\%$ under cubic regularization
and $2.09\%$ under $L_2$
regularization. At $\eta=0.01$,
the mean-field variants outperform
the best conventional initialization
in three of four cubic settings and
all four $L_2$ settings.
At the larger learning rate
$\eta=0.03$, conventional
initializations generally perform
better, although the differences
remain small. Across the displayed
settings, the largest increase in
mean test MSE relative to the best
conventional initialization is
$0.59\%$ for cubic regularization
and $0.86\%$ for $L_2$
regularization.

The learning curves in
Fig.~\ref{fig:landau-relu-sgd-updates}
show a similar early-training
advantage under both regularizers.
At $(\eta,\kappa)=(0.03,0.0045)$,
the fixed-ratio initialization
achieves $3.5\%$ lower test MSE
than He after 1,000 updates
with cubic regularization, and
$5.8\%$ lower test MSE under
$L_2$ regularization.
However, He eventually achieves
a slightly lower final test MSE
in both cases \footnote{The spikes in test MSE arise from the minibatches containing a California Housing observation with unusually high average room and bedroom counts per household. These minibatches produced large SGD updates and temporarily worsened test predictions. A $\log(1+x)$ transform of average occupancy can reduce the influence of extreme occupancy values and may improve test error, but we do not do this transform here.}.

The elapsed-time comparisons in
Fig.~\ref{fig:landau-relu-total-time}
indicate that mean-field-based
scaling is also computationally
competitive. At the same setting,
balanced initialization takes
$1.20$\,s under cubic regularization,
compared with $1.45$\,s for He,
a $17.2\%$ reduction in time to
stopping. Under $L_2$ regularization,
the corresponding times are
$1.41$\,s and $1.83$\,s,
a reduction of approximately
$23\%$. The fixed-ratio
initialization takes $1.37$\,s
and $1.62$\,s under the two
regularizers, respectively.

Overall, these results suggest that
mean-field-informed scaling can provide
a useful starting point for ReLU networks,
even when the optimal nonlinear weight
directions are unknown. The benefits
are not uniform across all tested settings,
but the method often achieves lower
test MSE early in training and remains
competitive in final predictive
performance. In some settings it also
reduces the total time needed to
return a trained predictor.

\section{Discussion}

In our work, we studied how the minimum of the training loss changes as the regularization strength is varied. By allowing the degree of the penalty on the weight matrices to vary,
we found a simple condition under which the optimization problem shows a continuous phase transition and hence admits a
Landau mean-field description near the critical point. For networks with
positively homogeneous activations, the penalty must grow with the same power
as the network output when all weights are scaled together. In linear and ReLU
networks, this means matching the penalty degree $q$ to the number of weight
layers $K$. For networks with smooth odd activations, the same behavior emerges near zero weights, where the mean-field description can be used to identify local minima of the training loss.
%\footnote{For a scalar-output linear network, this choice gives a \textit{group lasso penalty} with the entire predictor treated as one group~\cite{YuanLin:2006}.}

The Landau description also tells us how the weights and the minimized loss
approach the transition. We calculated the critical exponents, derived scaling
relations among them, and estimated each exponent independently across
regression datasets and networks of different depths, widths, and activation
functions. We found that the numerically measured exponents agreed with the mean-field predictions and that this agreement extended to networks where the
theory predicted exponents different from those of standard second order phase transitions (for example, in deeper $\tanh$
networks).

We next asked whether the mean-field solution could help train a network.
For linear networks with a depth-matched penalty, it gives the minimizing
weights directly from the training data. In our timing comparisons, this
reduced the time needed to obtain a predictor by about 99.8\% relative to the
fastest SGD-based alternative. For ReLU networks, we used the theory to choose
the starting scale of the weight matrices. Even with random weight directions,
this scale often gave lower test error early in training. In some settings the
advantage persisted to the end of training, particularly at smaller learning
rates. In others, a conventional initialization eventually caught up. 
% The scale
% derived from a cubic penalty also gave a useful starting point for training
% with $L_2$ weight decay. This is consistent with our linear regression results,
% where the two penalties gave similar test errors at the weak regularization
% strengths.

Our framework was applied to regression datasets with scalar outputs using an MSE loss function. A natural next step would be to extend this to classification type datasets with cross entropy loss,
% In a bias-free classifier,
% zero weights assign equal scores to all classes. %Expanding the loss around that prediction would let us ask whether the theory again selects a useful starting scale and whether it reduces the number of updates needed to reach a given validation accuracy.
and more generally to vector valued outputs, where we may have to
consider more than one scale, and which may provide a connection to the
% Earlier work on regularized linear networks and
% autoencoders shows that different directions can enter the learned predictor
% at different regularization strengths~\cite{Ladewig:2026,Kunin:2019}. 
Baik--Ben Arous--P\'ech\'e (BBP) transition. It would also be interesting to understand how much of our understanding can carry over to more complicated architectures, including transistors.
While there is no obvious theoretical extrapolation from the mean-field setup, the physics of critical phenomena provides a host of other tools that can help study, and perhaps optimize, the learning dynamics of such networks. Lastly, we would like to understand the effect of our initialization when scaled up to bigger systems, since, at least theoretically, one can expect an increasing payoff in the over-parametrized regime.

\section*{Acknowledgements}
 We used Claude and ChatGPT for coding assistance. JC is supported by J. Cotler’s Alfred P. Sloan Research Fellowship. DJ is supported by the Simons Collaboration for Celestial Holography. IK is supported by D. Tong's Simons Investigator Award. This material is based upon work supported by the U.S. Department of Energy, Office of Science, Office of High Energy and Nuclear Physics, under award number DE-SC0026551.
The work of Alexander Maloney is supported by the Simons Foundation Grant No. 12574.

\bibliographystyle{unsrtnat}
\bibliography{citation}

\begin{thebibliography}{113}
\providecommand{\natexlab}[1]{#1}
\providecommand{\url}[1]{\texttt{#1}}
\expandafter\ifx\csname urlstyle\endcsname\relax
  \providecommand{\doi}[1]{doi: #1}\else
  \providecommand{\doi}{doi: \begingroup \urlstyle{rm}\Url}\fi

\bibitem[Krogh and Hertz(1992)]{Krogh:1992}
Anders Krogh and John~A. Hertz.
\newblock A simple weight decay can improve generalization.
\newblock In \emph{Advances in Neural Information Processing Systems},
  volume~4, pages 950--957, 1992.

\bibitem[Loshchilov and Hutter(2019)]{Loshchilov:2019}
Ilya Loshchilov and Frank Hutter.
\newblock Decoupled weight decay regularization.
\newblock In \emph{International Conference on Learning Representations}, 2019.

\bibitem[Ziyin and Ueda(2023)]{ziyin2023}
Liu Ziyin and Masahito Ueda.
\newblock Zeroth, first, and second-order phase transitions in deep neural
  networks.
\newblock \emph{Phys. Rev. Research}, 5\penalty0 (4):\penalty0 043243, 2023.
\newblock \doi{10.1103/PhysRevResearch.5.043243}.

\bibitem[Kardar(2007)]{kardar_book}
Mehran Kardar.
\newblock \emph{Statistical Physics of Fields}.
\newblock Cambridge University Press, Cambridge, 2007.
\newblock \doi{10.1017/CBO9780511815881}.

\bibitem[Pathria and Beale(2011)]{Pathria:2011}
Raj~K. Pathria and Paul~D. Beale.
\newblock \emph{Statistical Mechanics}.
\newblock Academic Press, Oxford, third edition, 2011.
\newblock ISBN 978-0-12-382188-1.

\bibitem[Landau(1937)]{Landau:1937}
Lev~D. Landau.
\newblock On the theory of phase transitions.
\newblock \emph{Zh. Eksp. Teor. Fiz.}, 7:\penalty0 19--32, 1937.

\bibitem[Landau and Lifshitz(1980)]{LandauLifshitz:1980}
Lev~D. Landau and Evgeny~M. Lifshitz.
\newblock \emph{Statistical Physics, Part 1}, volume~5 of \emph{Course of
  Theoretical Physics}.
\newblock Pergamon Press, Oxford, third edition, 1980.

\bibitem[Hestness et~al.(2017)Hestness, Narang, Ardalani,
  et~al.]{Hestness:2017}
Joel Hestness, Sharan Narang, Newsha Ardalani, et~al.
\newblock Deep learning scaling is predictable, empirically.
\newblock \emph{arXiv preprint arXiv:1712.00409}, 2017.

\bibitem[Kaplan et~al.(2020)Kaplan, McCandlish, Henighan, et~al.]{Kaplan:2020}
Jared Kaplan, Sam McCandlish, Tom Henighan, et~al.
\newblock Scaling laws for neural language models.
\newblock \emph{arXiv preprint arXiv:2001.08361}, 2020.

\bibitem[Hoffmann et~al.(2022)Hoffmann, Borgeaud, Mensch,
  et~al.]{Hoffmann:2022}
Jordan Hoffmann, Sebastian Borgeaud, Arthur Mensch, et~al.
\newblock Training compute-optimal large language models.
\newblock \emph{arXiv preprint arXiv:2203.15556}, 2022.

\bibitem[Bahri et~al.(2021)Bahri, Dyer, Kaplan, Lee, and Sharma]{Bahri:2021}
Yasaman Bahri, Ethan Dyer, Jared Kaplan, Jaehoon Lee, and Utkarsh Sharma.
\newblock Explaining neural scaling laws.
\newblock \emph{arXiv preprint arXiv:2102.06701}, 2021.

\bibitem[Maloney et~al.(2022)Maloney, Roberts, and Sully]{Maloney:2022}
Alexander Maloney, Daniel~A. Roberts, and James Sully.
\newblock A solvable model of neural scaling laws.
\newblock \emph{arXiv preprint arXiv:2210.16859}, 2022.

\bibitem[Muennighoff et~al.(2023)Muennighoff, Rush, Barak,
  et~al.]{Muennighoff:2023}
Niklas Muennighoff, Alexander~M. Rush, Boaz Barak, et~al.
\newblock Scaling data-constrained language models.
\newblock \emph{arXiv preprint arXiv:2305.16264}, 2023.

\bibitem[Caballero et~al.(2022)Caballero, Gupta, Rish, and
  Krueger]{Caballero:2022}
Ethan Caballero, Kshitij Gupta, Irina Rish, and David Krueger.
\newblock Broken neural scaling laws.
\newblock \emph{arXiv preprint arXiv:2210.14891}, 2022.

\bibitem[Brown et~al.(2020)Brown, Mann, Ryder, et~al.]{Brown:2020}
Tom~B. Brown, Benjamin Mann, Nick Ryder, et~al.
\newblock Language models are few-shot learners.
\newblock \emph{arXiv preprint arXiv:2005.14165}, 2020.

\bibitem[Rae et~al.(2021)Rae, Borgeaud, Cai, et~al.]{Rae:2021}
Jack~W. Rae, Sebastian Borgeaud, Trevor Cai, et~al.
\newblock Scaling language models: Methods, analysis \& insights from training
  {Gopher}.
\newblock \emph{arXiv preprint arXiv:2112.11446}, 2021.

\bibitem[Chowdhery et~al.(2022)Chowdhery, Narang, Devlin,
  et~al.]{Chowdhery:2022}
Aakanksha Chowdhery, Sharan Narang, Jacob Devlin, et~al.
\newblock {PaLM}: Scaling language modeling with pathways.
\newblock \emph{arXiv preprint arXiv:2204.02311}, 2022.

\bibitem[Fedus et~al.(2021)Fedus, Zoph, and Shazeer]{Fedus:2021}
William Fedus, Barret Zoph, and Noam Shazeer.
\newblock {Switch Transformers}: Scaling to trillion parameter models with
  simple and efficient sparsity.
\newblock \emph{arXiv preprint arXiv:2101.03961}, 2021.

\bibitem[Du et~al.(2022)Du, Huang, Dai, et~al.]{Du:2022}
Nan Du, Yanping Huang, Andrew~M. Dai, et~al.
\newblock {GLaM}: Efficient scaling of language models with mixture-of-experts.
\newblock \emph{arXiv preprint arXiv:2112.06905}, 2022.

\bibitem[Clark et~al.(2022)Clark, de~las Casas, Guy, et~al.]{Clark:2022}
Aidan Clark, Diego de~las Casas, Aurelia Guy, et~al.
\newblock Unified scaling laws for routed language models.
\newblock In \emph{Proceedings of the 39th International Conference on Machine
  Learning}, volume 162 of \emph{Proceedings of Machine Learning Research},
  pages 4057--4086, 2022.

\bibitem[{DeepSeek-AI} et~al.(2024){DeepSeek-AI}, Bi, Chen, et~al.]{Bi:2024}
{DeepSeek-AI}, Xiao Bi, Deli Chen, et~al.
\newblock {DeepSeek LLM}: Scaling open-source language models with longtermism.
\newblock \emph{arXiv preprint arXiv:2401.02954}, 2024.

\bibitem[Sardana et~al.(2024)Sardana, Portes, Doubov, and
  Frankle]{Sardana:2024}
Nikhil Sardana, Jacob Portes, Sasha Doubov, and Jonathan Frankle.
\newblock Beyond {Chinchilla}-optimal: Accounting for inference in language
  model scaling laws.
\newblock \emph{arXiv preprint arXiv:2401.00448}, 2024.

\bibitem[Ye et~al.(2024)Ye, Liu, Sun, Zhou, Zhan, and Qiu]{Ye:2024}
Jiasheng Ye, Peiju Liu, Tianxiang Sun, Yunhua Zhou, Jun Zhan, and Xipeng Qiu.
\newblock Data mixing laws: Optimizing data mixtures by predicting language
  modeling performance.
\newblock \emph{arXiv preprint arXiv:2403.16952}, 2024.

\bibitem[Krajewski et~al.(2024)Krajewski, Ludziejewski, Adamczewski,
  et~al.]{Krajewski:2024}
Jakub Krajewski, Jan Ludziejewski, Kamil Adamczewski, et~al.
\newblock Scaling laws for fine-grained mixture of experts.
\newblock \emph{arXiv preprint arXiv:2402.07871}, 2024.

\bibitem[Shuai et~al.(2024)Shuai, Wang, Wu, Jiang, and Ren]{Shuai:2024}
Xian Shuai, Yiding Wang, Yimeng Wu, Xin Jiang, and Xiaozhe Ren.
\newblock Scaling law for language models training considering batch size.
\newblock \emph{arXiv preprint arXiv:2412.01505}, 2024.

\bibitem[McCandlish et~al.(2018)McCandlish, Kaplan, Amodei, and {OpenAI Dota
  Team}]{McCandlish:2018}
Sam McCandlish, Jared Kaplan, Dario Amodei, and {OpenAI Dota Team}.
\newblock An empirical model of large-batch training.
\newblock \emph{arXiv preprint arXiv:1812.06162}, 2018.

\bibitem[Shallue et~al.(2019)Shallue, Lee, Antognini, Sohl-Dickstein, Frostig,
  and Dahl]{Shallue:2019}
Christopher~J. Shallue, Jaehoon Lee, Joseph~M. Antognini, Jascha
  Sohl-Dickstein, Roy Frostig, and George~E. Dahl.
\newblock Measuring the effects of data parallelism on neural network training.
\newblock \emph{Journal of Machine Learning Research}, 20:\penalty0 112, 2019.

\bibitem[Alabdulmohsin et~al.(2022)Alabdulmohsin, Neyshabur, and
  Zhai]{Alabdulmohsin:2022}
Ibrahim Alabdulmohsin, Behnam Neyshabur, and Xiaohua Zhai.
\newblock Revisiting neural scaling laws in language and vision.
\newblock \emph{arXiv preprint arXiv:2209.06640}, 2022.

\bibitem[Tay et~al.(2022)Tay, Dehghani, Abnar, et~al.]{Tay:2022}
Yi~Tay, Mostafa Dehghani, Samira Abnar, et~al.
\newblock Scaling laws vs model architectures: How does inductive bias
  influence scaling?
\newblock \emph{arXiv preprint arXiv:2207.10551}, 2022.

\bibitem[Filipovich et~al.(2022)Filipovich, Cappelli, Hesslow, and
  Launay]{Filipovich:2022}
Matthew~J. Filipovich, Alessandro Cappelli, Daniel Hesslow, and Julien Launay.
\newblock Scaling laws beyond backpropagation.
\newblock \emph{arXiv preprint arXiv:2210.14593}, 2022.

\bibitem[Rosenfeld et~al.(2019)Rosenfeld, Rosenfeld, Belinkov, and
  Shavit]{Rosenfeld:2019}
Jonathan~S. Rosenfeld, Amir Rosenfeld, Yonatan Belinkov, and Nir Shavit.
\newblock A constructive prediction of the generalization error across scales.
\newblock \emph{arXiv preprint arXiv:1909.12673}, 2019.

\bibitem[Henighan et~al.(2020)Henighan, Kaplan, Katz, et~al.]{Henighan:2020}
Tom Henighan, Jared Kaplan, Mor Katz, et~al.
\newblock Scaling laws for autoregressive generative modeling.
\newblock \emph{arXiv preprint arXiv:2010.14701}, 2020.

\bibitem[Hernandez et~al.(2021)Hernandez, Kaplan, Henighan, and
  McCandlish]{Hernandez:2021}
Danny Hernandez, Jared Kaplan, Tom Henighan, and Sam McCandlish.
\newblock Scaling laws for transfer.
\newblock \emph{arXiv preprint arXiv:2102.01293}, 2021.

\bibitem[Gordon et~al.(2021)Gordon, Duh, and Kaplan]{Gordon:2021}
Mitchell~A. Gordon, Kevin Duh, and Jared Kaplan.
\newblock Data and parameter scaling laws for neural machine translation.
\newblock In \emph{Proceedings of the 2021 Conference on Empirical Methods in
  Natural Language Processing}, pages 5915--5922, 2021.

\bibitem[Ghorbani et~al.(2021)Ghorbani, Firat, Freitag, et~al.]{Ghorbani:2021}
Behrooz Ghorbani, Orhan Firat, Markus Freitag, et~al.
\newblock Scaling laws for neural machine translation.
\newblock \emph{arXiv preprint arXiv:2109.07740}, 2021.

\bibitem[Isik et~al.(2024)Isik, Ponomareva, Hazimeh, Paparas, Vassilvitskii,
  and Koyejo]{Isik:2024}
Berivan Isik, Natalia Ponomareva, Hussein Hazimeh, Dimitris Paparas, Sergei
  Vassilvitskii, and Sanmi Koyejo.
\newblock Scaling laws for downstream task performance of large language
  models.
\newblock \emph{arXiv preprint arXiv:2402.04177}, 2024.

\bibitem[Kalajdzievski(2024)]{Kalajdzievski:2024}
Damjan Kalajdzievski.
\newblock Scaling laws for forgetting when fine-tuning large language models.
\newblock \emph{arXiv preprint arXiv:2401.05605}, 2024.

\bibitem[Lin et~al.(2024)Lin, Dong, Xie, and Zhang]{Lin:2024}
Jiayi Lin, Hande Dong, Yutao Xie, and Lei Zhang.
\newblock Scaling laws behind code understanding model.
\newblock \emph{arXiv preprint arXiv:2402.12813}, 2024.

\bibitem[Gu et~al.(2023)Gu, Shivakumar, Kolehmainen, Gandhe, Rastrow, and
  Bulyko]{Gu:2023}
Yile Gu, Prashanth~Gurunath Shivakumar, Jari Kolehmainen, Ankur Gandhe, Ariya
  Rastrow, and Ivan Bulyko.
\newblock Scaling laws for discriminative speech recognition rescoring models.
\newblock \emph{arXiv preprint arXiv:2306.15815}, 2023.

\bibitem[Serrano et~al.(2024)Serrano, Ciudad, and Molina]{Serrano:2024}
Yaiza Serrano, Alvaro Ciudad, and Alexis Molina.
\newblock Are protein language models compute optimal?
\newblock \emph{arXiv preprint arXiv:2406.07249}, 2024.

\bibitem[Hilton et~al.(2023)Hilton, Tang, and Schulman]{Hilton:2023}
Jacob Hilton, Jie Tang, and John Schulman.
\newblock Scaling laws for single-agent reinforcement learning.
\newblock \emph{arXiv preprint arXiv:2301.13442}, 2023.

\bibitem[Gao et~al.(2022)Gao, Schulman, and Hilton]{Gao:2022}
Leo Gao, John Schulman, and Jacob Hilton.
\newblock Scaling laws for reward model overoptimization.
\newblock \emph{arXiv preprint arXiv:2210.10760}, 2022.

\bibitem[Zhai et~al.(2021)Zhai, Kolesnikov, Houlsby, and Beyer]{Zhai:2021}
Xiaohua Zhai, Alexander Kolesnikov, Neil Houlsby, and Lucas Beyer.
\newblock Scaling vision transformers.
\newblock \emph{arXiv preprint arXiv:2106.04560}, 2021.

\bibitem[Dehghani et~al.(2023)Dehghani, Djolonga, Mustafa,
  et~al.]{Dehghani:2023}
Mostafa Dehghani, Josip Djolonga, Basil Mustafa, et~al.
\newblock Scaling vision transformers to 22 billion parameters.
\newblock \emph{arXiv preprint arXiv:2302.05442}, 2023.

\bibitem[Aghajanyan et~al.(2023)Aghajanyan, Yu, Conneau,
  et~al.]{Aghajanyan:2023}
Armen Aghajanyan, Lili Yu, Alexis Conneau, et~al.
\newblock Scaling laws for generative mixed-modal language models.
\newblock In \emph{International Conference on Machine Learning}, 2023.

\bibitem[Fan et~al.(2023)Fan, Chen, Krishnan, Katabi, Isola, and
  Tian]{Fan:2023}
Lijie Fan, Kaifeng Chen, Dilip Krishnan, Dina Katabi, Phillip Isola, and
  Yonglong Tian.
\newblock Scaling laws of synthetic images for model training \ldots{} for now.
\newblock \emph{arXiv preprint arXiv:2312.04567}, 2023.

\bibitem[Liang et~al.(2024)Liang, He, Yang, and Dai]{Liang:2024}
Zhengyang Liang, Hao He, Ceyuan Yang, and Bo~Dai.
\newblock Scaling laws for diffusion transformers.
\newblock \emph{arXiv preprint arXiv:2410.08184}, 2024.

\bibitem[Yin et~al.(2024)Yin, Zhao, Zheng, et~al.]{Yin:2024}
Yuanyang Yin, Yaqi Zhao, Mingwu Zheng, et~al.
\newblock Towards precise scaling laws for video diffusion transformers.
\newblock \emph{arXiv preprint arXiv:2411.17470}, 2024.

\bibitem[Shukor et~al.(2025)Shukor, Fini, Turrisi~da Costa, Cord, Susskind, and
  El-Nouby]{Shukor:2025}
Mustafa Shukor, Enrico Fini, Victor~Guilherme Turrisi~da Costa, Matthieu Cord,
  Joshua Susskind, and Alaaeldin El-Nouby.
\newblock Scaling laws for native multimodal models.
\newblock \emph{arXiv preprint arXiv:2504.07951}, 2025.

\bibitem[Baum(1988)]{Baum:1988}
Eric~B. Baum.
\newblock On the capabilities of multilayer perceptrons.
\newblock \emph{Journal of Complexity}, 4\penalty0 (3):\penalty0 193--215,
  1988.
\newblock \doi{10.1016/0885-064X(88)90020-9}.

\bibitem[Bubeck et~al.(2020)Bubeck, Eldan, Lee, and Mikulincer]{Bubeck:2020}
S{\'e}bastien Bubeck, Ronen Eldan, Yin~Tat Lee, and Dan Mikulincer.
\newblock Network size and weights size for memorization with two-layers neural
  networks.
\newblock In \emph{Advances in Neural Information Processing Systems 33}, 2020.

\bibitem[Zhou and Montanari(2022)]{Zhou:2022}
Kangjie Zhou and Andrea Montanari.
\newblock High-dimensional projection pursuit: Outer bounds and applications to
  interpolation in neural networks.
\newblock In \emph{Proceedings of the 35th Conference on Learning Theory},
  volume 178 of \emph{Proceedings of Machine Learning Research}, pages
  5525--5527, 2022.

\bibitem[Diaconis and Freedman(1984)]{Diaconis:1984}
Persi Diaconis and David Freedman.
\newblock Asymptotics of graphical projection pursuit.
\newblock \emph{The Annals of Statistics}, 12\penalty0 (3):\penalty0 793--815,
  1984.
\newblock \doi{10.1214/aos/1176346703}.

\bibitem[Spigler et~al.(2019)Spigler, Geiger, d'Ascoli, Sagun, Biroli, and
  Wyart]{Spigler:2019}
Stefano Spigler, Mario Geiger, St{\'e}phane d'Ascoli, Levent Sagun, Giulio
  Biroli, and Matthieu Wyart.
\newblock A jamming transition from under- to over-parametrization affects
  generalization in deep learning.
\newblock \emph{Journal of Physics A: Mathematical and Theoretical},
  52\penalty0 (47):\penalty0 474001, 2019.
\newblock \doi{10.1088/1751-8121/ab4c8b}.

\bibitem[Geiger et~al.(2019)Geiger, Spigler, d'Ascoli, Sagun, Baity-Jesi,
  Biroli, and Wyart]{Geiger:2019}
Mario Geiger, Stefano Spigler, St{\'e}phane d'Ascoli, Levent Sagun, Marco
  Baity-Jesi, Giulio Biroli, and Matthieu Wyart.
\newblock Jamming transition as a paradigm to understand the loss landscape of
  deep neural networks.
\newblock \emph{Phys. Rev. E}, 100\penalty0 (1):\penalty0 012115, 2019.
\newblock \doi{10.1103/PhysRevE.100.012115}.

\bibitem[Belkin et~al.(2019)Belkin, Hsu, Ma, and Mandal]{Belkin:2019}
Mikhail Belkin, Daniel Hsu, Siyuan Ma, and Soumik Mandal.
\newblock Reconciling modern machine-learning practice and the classical
  bias--variance trade-off.
\newblock \emph{Proceedings of the National Academy of Sciences}, 116\penalty0
  (32):\penalty0 15849--15854, 2019.
\newblock \doi{10.1073/pnas.1903070116}.

\bibitem[Rubin et~al.(2024)Rubin, Seroussi, and Ringel]{Rubin:2024grokking}
Noa Rubin, Inbar Seroussi, and Zohar Ringel.
\newblock Grokking as a first order phase transition in two layer networks.
\newblock In \emph{The Twelfth International Conference on Learning
  Representations}, 2024.

\bibitem[Ersoy and Wiesner(2026)]{Ersoy:2026}
Ibrahim~Talha Ersoy and Karoline Wiesner.
\newblock Noise-driven escape from metastable phases explains grokking in deep
  neural networks.
\newblock \emph{arXiv preprint arXiv:2606.17120}, 2026.

\bibitem[Seroussi et~al.(2023)Seroussi, Naveh, and
  Ringel]{Seroussi:2023thermodynamic}
Inbar Seroussi, Gadi Naveh, and Zohar Ringel.
\newblock Separation of scales and a thermodynamic description of feature
  learning in some {CNNs}.
\newblock \emph{Nature Communications}, 14\penalty0 (1):\penalty0 908, 2023.
\newblock \doi{10.1038/s41467-023-36361-y}.

\bibitem[Ziyin et~al.(2023)Ziyin, Lubana, Ueda, and Tanaka]{Ziyin:2023ssl}
Liu Ziyin, Ekdeep~Singh Lubana, Masahito Ueda, and Hidenori Tanaka.
\newblock What shapes the loss landscape of self-supervised learning?
\newblock In \emph{The Eleventh International Conference on Learning
  Representations}, 2023.

\bibitem[Ziyin et~al.(2025)Ziyin, Xu, and
  Chuang]{Ziyin:2025neuralthermodynamics}
Liu Ziyin, Yizhou Xu, and Isaac~L. Chuang.
\newblock Neural thermodynamics: Entropic forces in deep and universal
  representation learning.
\newblock In \emph{Advances in Neural Information Processing Systems 38}, 2025.
\newblock \doi{10.52202/085713-1877}.

\bibitem[Seung et~al.(1992)Seung, Sompolinsky, and Tishby]{Seung:1992}
H.~S. Seung, H.~Sompolinsky, and N.~Tishby.
\newblock Statistical mechanics of learning from examples.
\newblock \emph{Phys. Rev. A}, 45\penalty0 (8):\penalty0 6056--6091, 1992.
\newblock \doi{10.1103/PhysRevA.45.6056}.

\bibitem[Watkin et~al.(1993)Watkin, Rau, and Biehl]{Watkin:1993}
T.~L.~H. Watkin, A.~Rau, and M.~Biehl.
\newblock The statistical mechanics of learning a rule.
\newblock \emph{Rev. Mod. Phys.}, 65\penalty0 (2):\penalty0 499--556, 1993.
\newblock \doi{10.1103/RevModPhys.65.499}.

\bibitem[Engel and Van~den Broeck(2001)]{Engel:2001}
Andreas Engel and Christian Van~den Broeck.
\newblock \emph{Statistical Mechanics of Learning}.
\newblock Cambridge University Press, Cambridge, 2001.
\newblock \doi{10.1017/CBO9781139164542}.

\bibitem[Bahri et~al.(2020)Bahri, Kadmon, Pennington, Schoenholz,
  Sohl-Dickstein, and Ganguli]{Bahri:2020}
Yasaman Bahri, Jonathan Kadmon, Jeffrey Pennington, Samuel~S. Schoenholz,
  Jascha Sohl-Dickstein, and Surya Ganguli.
\newblock Statistical mechanics of deep learning.
\newblock \emph{Annual Review of Condensed Matter Physics}, 11:\penalty0
  501--528, 2020.
\newblock \doi{10.1146/annurev-conmatphys-031119-050745}.

\bibitem[Arola-Fern{\'a}ndez and Lacasa(2024)]{ArolaFernandez:2024collective}
Llu{\'i}s Arola-Fern{\'a}ndez and Lucas Lacasa.
\newblock An effective theory of collective deep learning.
\newblock \emph{Phys. Rev. Research}, 6:\penalty0 L042040, 2024.
\newblock \doi{10.1103/PhysRevResearch.6.L042040}.

\bibitem[Proca et~al.(2025)Proca, Domin{\'e}, Shanahan, and
  Mediano]{Proca:2025lrnn}
Alexandra~Maria Proca, Cl{\'e}mentine Carla~Juliette Domin{\'e}, Murray
  Shanahan, and Pedro A.~M. Mediano.
\newblock Learning dynamics in linear recurrent neural networks.
\newblock In \emph{Proceedings of the 42nd International Conference on Machine
  Learning}, volume 267 of \emph{Proceedings of Machine Learning Research},
  pages 49860--49902, 2025.

\bibitem[Tadjimuratov(2026)]{Tadjimuratov:2026radial}
Pulat~Sadullayevich Tadjimuratov.
\newblock A radial {Landau} expansion for a two-layer network with stochastic
  gradient noise.
\newblock SSRN preprint, 2026.

\bibitem[Ladewig et~al.(2026)Ladewig, Ersoy, and Wiesner]{Ladewig:2026}
Bjorn Ladewig, Ibrahim~Talha Ersoy, and Karoline Wiesner.
\newblock Cascading through the hierarchy: Regularizer-induced feature
  detection as phase transitions in deep linear neural networks.
\newblock \emph{arXiv preprint arXiv:2608.06597}, 2026.

\bibitem[Ersoy and Wiesner(2025)]{Ersoy:2025}
Ibrahim~Talha Ersoy and Karoline Wiesner.
\newblock Phase transitions between accuracy regimes in {$L_2$} regularized
  deep neural networks.
\newblock \emph{arXiv preprint arXiv:2505.06597}, 2025.

\bibitem[Ersoy et~al.(2025)Ersoy, Cardozo~Licha, and
  Wiesner]{Ersoy:2025hierarchy}
Ibrahim~Talha Ersoy, Andr{\'e}s~Fernando Cardozo~Licha, and Karoline Wiesner.
\newblock Phase transitions reveal hierarchical structure in deep neural
  networks.
\newblock \emph{arXiv preprint arXiv:2512.11866}, 2025.

\bibitem[Wang et~al.(2026)Wang, He, and Cui]{Wang:2026}
Pinli Wang, Yue He, and Peng Cui.
\newblock From objectives to what models learn: A {Landau} theory of invariant
  learning.
\newblock \emph{arXiv preprint arXiv:2608.09396}, 2026.

\bibitem[Frank and Friedman(1993)]{FrankFriedman:1993}
Ildiko~E. Frank and Jerome~H. Friedman.
\newblock A statistical view of some chemometrics regression tools.
\newblock \emph{Technometrics}, 35\penalty0 (2):\penalty0 109--135, 1993.
\newblock \doi{10.1080/00401706.1993.10485033}.

\bibitem[Fu(1998)]{Fu:1998}
Wenjiang~J. Fu.
\newblock Penalized regressions: The bridge versus the lasso.
\newblock \emph{Journal of Computational and Graphical Statistics}, 7\penalty0
  (3):\penalty0 397--416, 1998.
\newblock \doi{10.1080/10618600.1998.10474784}.

\bibitem[Knight and Fu(2000)]{KnightFu:2000}
Keith Knight and Wenjiang Fu.
\newblock Asymptotics for lasso-type estimators.
\newblock \emph{The Annals of Statistics}, 28\penalty0 (5):\penalty0
  1356--1378, 2000.
\newblock \doi{10.1214/aos/1015957397}.

\bibitem[Fan and Li(2001)]{Fan:2001}
Jianqing Fan and Runze Li.
\newblock Variable selection via nonconcave penalized likelihood and its oracle
  properties.
\newblock \emph{Journal of the American Statistical Association}, 96\penalty0
  (456):\penalty0 1348--1360, 2001.
\newblock \doi{10.1198/016214501753382273}.

\bibitem[Antoniadis and Fan(2001)]{Antoniadis:2001}
Anestis Antoniadis and Jianqing Fan.
\newblock Regularization of wavelet approximations.
\newblock \emph{Journal of the American Statistical Association}, 96\penalty0
  (455):\penalty0 939--967, 2001.
\newblock \doi{10.1198/016214501753208942}.

\bibitem[Grandvalet and Canu(1998)]{Grandvalet:1998}
Yves Grandvalet and St{\'e}phane Canu.
\newblock Outcomes of the equivalence of adaptive ridge with least absolute
  shrinkage.
\newblock In \emph{Advances in Neural Information Processing Systems},
  volume~11, pages 445--451, 1998.

\bibitem[Hoff(2017)]{Hoff:2017}
Peter~D. Hoff.
\newblock Lasso, fractional norm and structured sparse estimation using a
  {Hadamard} product parametrization.
\newblock \emph{Computational Statistics \& Data Analysis}, 115:\penalty0
  186--198, 2017.
\newblock \doi{10.1016/j.csda.2017.06.007}.

\bibitem[Tibshirani(2021)]{Tibshirani:2021}
Ryan~J. Tibshirani.
\newblock Equivalences between sparse models and neural networks.
\newblock Technical note, Carnegie Mellon University, 2021.
\newblock URL \url{https://www.stat.cmu.edu/~ryantibs/papers/sparsitynn.pdf}.

\bibitem[Dai et~al.(2021)Dai, Karzand, and Srebro]{Dai:2021}
Zhen Dai, Mina Karzand, and Nathan Srebro.
\newblock Representation costs of linear neural networks: Analysis and design.
\newblock In \emph{Advances in Neural Information Processing Systems},
  volume~34, 2021.

\bibitem[Ziyin et~al.(2022)Ziyin, Li, and Meng]{Ziyin:2022exact}
Liu Ziyin, Botao Li, and Xiangming Meng.
\newblock Exact solutions of a deep linear network.
\newblock In \emph{Advances in Neural Information Processing Systems}, 2022.
\newblock URL \url{https://arxiv.org/abs/2202.04777}.

\bibitem[Taghvaei et~al.(2017)Taghvaei, Kim, and Mehta]{Taghvaei:2017}
Amirhossein Taghvaei, Jin~W. Kim, and Prashant~G. Mehta.
\newblock How regularization affects the critical points in linear networks.
\newblock In \emph{Advances in Neural Information Processing Systems},
  volume~30, 2017.

\bibitem[Mehta et~al.(2022)Mehta, Chen, Tang, and Hauenstein]{Mehta:2022}
Dhagash Mehta, Tianran Chen, Tingting Tang, and Jonathan~D. Hauenstein.
\newblock The loss surface of deep linear networks viewed through the algebraic
  geometry lens.
\newblock \emph{IEEE Transactions on Pattern Analysis and Machine
  Intelligence}, 44\penalty0 (9):\penalty0 5664--5680, 2022.
\newblock \doi{10.1109/TPAMI.2021.3071289}.

\bibitem[Mianjy et~al.(2018)Mianjy, Arora, and Vidal]{Mianjy:2018}
Poorya Mianjy, Raman Arora, and Rene Vidal.
\newblock On the implicit bias of dropout.
\newblock In \emph{Proceedings of the 35th International Conference on Machine
  Learning}, volume~80 of \emph{Proceedings of Machine Learning Research},
  pages 3540--3548, 2018.

\bibitem[Mianjy and Arora(2019)]{MianjyArora:2019}
Poorya Mianjy and Raman Arora.
\newblock On dropout and nuclear norm regularization.
\newblock In \emph{Proceedings of the 36th International Conference on Machine
  Learning}, volume~97 of \emph{Proceedings of Machine Learning Research},
  pages 4575--4584, 2019.

\bibitem[Ongie and Parhi(2026)]{Ongie:2026}
Greg Ongie and Rahul Parhi.
\newblock Representation costs in data science: Foundations and the
  quasi-{Banach} spaces of deep neural networks.
\newblock \emph{arXiv preprint arXiv:2606.14954}, 2026.

\bibitem[Biehl et~al.(1998)Biehl, Schl{\"o}sser, and Ahr]{Biehl:1998}
M.~Biehl, E.~Schl{\"o}sser, and M.~Ahr.
\newblock Phase transitions in soft-committee machines.
\newblock \emph{Europhysics Letters}, 44\penalty0 (2):\penalty0 261--267, 1998.
\newblock \doi{10.1209/epl/i1998-00466-6}.

\bibitem[Oostwal et~al.(2021)Oostwal, Straat, and Biehl]{Oostwal:2021}
Elisa Oostwal, Michiel Straat, and Michael Biehl.
\newblock Hidden unit specialization in layered neural networks: {ReLU} vs.
  sigmoidal activation.
\newblock \emph{Physica A: Statistical Mechanics and its Applications},
  564:\penalty0 125517, 2021.
\newblock \doi{10.1016/j.physa.2020.125517}.

\bibitem[Citton et~al.(2025)Citton, Richert, and Biehl]{Citton:2025}
Otavio Citton, Frederieke Richert, and Michael Biehl.
\newblock Phase transition analysis for shallow neural networks with arbitrary
  activation functions.
\newblock \emph{Physica A: Statistical Mechanics and its Applications},
  660:\penalty0 130356, 2025.
\newblock \doi{10.1016/j.physa.2025.130356}.

\bibitem[Afanah and Rosenow(2026)]{Afanah:2026}
Assem Afanah and Bernd Rosenow.
\newblock Continuous specialization transition in the soft committee machine
  with {ReLU} activation.
\newblock \emph{arXiv preprint arXiv:2603.20010}, 2026.

\bibitem[Chakravarty and Jain(2021)]{chakravarty_jain_2021}
Joydeep Chakravarty and Diksha Jain.
\newblock Critical exponents for higher order phase transitions: {Landau}
  theory and {RG} flow.
\newblock \emph{Journal of Statistical Mechanics: Theory and Experiment},
  2021\penalty0 (9), 2021.
\newblock \doi{10.1088/1742-5468/ac1f11}.

\bibitem[Pace and Barry(1997)]{pace1997}
R.~Kelley Pace and Ronald Barry.
\newblock Sparse spatial autoregressions.
\newblock \emph{Statistics \& Probability Letters}, 33\penalty0 (3):\penalty0
  291--297, 1997.
\newblock \doi{10.1016/S0167-7152(96)00140-X}.

\bibitem[Hamidieh(2018)]{hamidieh2018data}
Kam Hamidieh.
\newblock {Superconductivty Data}.
\newblock UCI Machine Learning Repository, 2018.
\newblock URL \url{https://doi.org/10.24432/C53P47}.
\newblock Dataset.

\bibitem[Glorot and Bengio(2010)]{glorot2010understanding}
Xavier Glorot and Yoshua Bengio.
\newblock Understanding the difficulty of training deep feedforward neural
  networks.
\newblock In \emph{Proceedings of the Thirteenth International Conference on
  Artificial Intelligence and Statistics}, volume~9 of \emph{Proceedings of
  Machine Learning Research}, pages 249--256. PMLR, 2010.
\newblock URL \url{https://proceedings.mlr.press/v9/glorot10a.html}.

\bibitem[He et~al.(2015)He, Zhang, Ren, and Sun]{he2015delving}
Kaiming He, Xiangyu Zhang, Shaoqing Ren, and Jian Sun.
\newblock Delving deep into rectifiers: Surpassing human-level performance on
  imagenet classification.
\newblock In \emph{Proceedings of the IEEE International Conference on Computer
  Vision (ICCV)}, pages 1026--1034, 2015.
\newblock \doi{10.1109/ICCV.2015.123}.
\newblock URL
  \url{https://openaccess.thecvf.com/content_iccv_2015/html/He_Delving_Deep_into_ICCV_2015_paper.html}.

\bibitem[Saxe et~al.(2014)Saxe, McClelland, and Ganguli]{saxe2014exact}
Andrew~M. Saxe, James~L. McClelland, and Surya Ganguli.
\newblock Exact solutions to the nonlinear dynamics of learning in deep linear
  neural networks.
\newblock In \emph{International Conference on Learning Representations
  (ICLR)}, 2014.
\newblock URL \url{https://mlanthology.org/iclr/2014/saxe2014iclr-exact/}.

\bibitem[Mishkin and Matas(2016)]{mishkin2016good}
Dmytro Mishkin and Jiri Matas.
\newblock All you need is a good init.
\newblock In \emph{International Conference on Learning Representations
  (ICLR)}, 2016.
\newblock URL \url{https://arxiv.org/abs/1511.06422}.

\bibitem[Dauphin and Schoenholz(2019)]{dauphin2019metainit}
Yann~N. Dauphin and Samuel~S. Schoenholz.
\newblock {MetaInit}: Initializing learning by learning to initialize.
\newblock In \emph{Advances in Neural Information Processing Systems},
  volume~32, 2019.
\newblock URL
  \url{https://proceedings.neurips.cc/paper/2019/hash/876e8108f87eb61877c6263228b67256-Abstract.html}.

\bibitem[Zhu et~al.(2021)Zhu, Ni, Xu, Kong, Huang, and
  Goldstein]{zhu2021gradinit}
Chen Zhu, Renkun Ni, Zheng Xu, Kezhi Kong, W.~Ronny Huang, and Tom Goldstein.
\newblock {GradInit}: Learning to initialize neural networks for stable and
  efficient training.
\newblock In \emph{Advances in Neural Information Processing Systems},
  volume~34, 2021.
\newblock URL
  \url{https://proceedings.neurips.cc/paper_files/paper/2021/hash/88ae6372cfdc5df69a976e893f4d554b-Abstract.html}.

\bibitem[Erdogmus et~al.(2005)Erdogmus, Fontenla-Romero, Principe,
  Alonso-Betanzos, and Castillo]{Erdogmus:2005}
Deniz Erdogmus, Oscar Fontenla-Romero, Jose~C. Principe, Amparo
  Alonso-Betanzos, and Enrique Castillo.
\newblock Linear-least-squares initialization of multilayer perceptrons through
  backpropagation of the desired response.
\newblock \emph{IEEE Transactions on Neural Networks}, 16\penalty0
  (2):\penalty0 325--337, 2005.
\newblock \doi{10.1109/TNN.2004.841777}.

\bibitem[Kr{\"a}henb{\"u}hl et~al.(2016)Kr{\"a}henb{\"u}hl, Doersch, Donahue,
  and Darrell]{Krahenbuhl:2016}
Philipp Kr{\"a}henb{\"u}hl, Carl Doersch, Jeff Donahue, and Trevor Darrell.
\newblock Data-dependent initializations of convolutional neural networks.
\newblock In \emph{International Conference on Learning Representations}, 2016.

\bibitem[Poole et~al.(2016)Poole, Lahiri, Raghu, Sohl-Dickstein, and
  Ganguli]{Poole:2016}
Ben Poole, Subhaneil Lahiri, Maithra Raghu, Jascha Sohl-Dickstein, and Surya
  Ganguli.
\newblock Exponential expressivity in deep neural networks through transient
  chaos.
\newblock In \emph{Advances in Neural Information Processing Systems},
  volume~29, 2016.

\bibitem[Schoenholz et~al.(2017)Schoenholz, Gilmer, Ganguli, and
  Sohl-Dickstein]{Schoenholz:2017}
Samuel~S. Schoenholz, Justin Gilmer, Surya Ganguli, and Jascha Sohl-Dickstein.
\newblock Deep information propagation.
\newblock In \emph{International Conference on Learning Representations}, 2017.

\bibitem[Mei et~al.(2018)Mei, Montanari, and Nguyen]{Mei:2018}
Song Mei, Andrea Montanari, and Phan-Minh Nguyen.
\newblock A mean field view of the landscape of two-layer neural networks.
\newblock \emph{Proceedings of the National Academy of Sciences}, 115\penalty0
  (33):\penalty0 E7665--E7671, 2018.
\newblock \doi{10.1073/pnas.1806579115}.

\bibitem[Roberts et~al.(2022)Roberts, Yaida, and Hanin]{Roberts:2022}
Daniel~A. Roberts, Sho Yaida, and Boris Hanin.
\newblock \emph{The Principles of Deep Learning Theory}.
\newblock Cambridge University Press, Cambridge, 2022.
\newblock \doi{10.1017/9781009023405}.

\bibitem[Neyshabur et~al.(2015)Neyshabur, Salakhutdinov, and
  Srebro]{neyshabur2015pathsgd}
Behnam Neyshabur, Ruslan Salakhutdinov, and Nathan Srebro.
\newblock {Path-SGD}: Path-normalized optimization in deep neural networks.
\newblock In \emph{Advances in Neural Information Processing Systems},
  volume~28, 2015.

\bibitem[Du et~al.(2018)Du, Hu, and Lee]{du2018algorithmic}
Simon~S. Du, Wei Hu, and Jason~D. Lee.
\newblock Algorithmic regularization in learning deep homogeneous models:
  Layers are automatically balanced.
\newblock In \emph{Advances in Neural Information Processing Systems},
  volume~31, pages 382--393, 2018.
\newblock URL \url{https://arxiv.org/abs/1806.00900}.

\bibitem[Pilanci and Ergen(2020)]{Pilanci:2020}
Mert Pilanci and Tolga Ergen.
\newblock Neural networks are convex regularizers: Exact polynomial-time convex
  optimization formulations for two-layer networks.
\newblock In \emph{Proceedings of the 37th International Conference on Machine
  Learning}, volume 119 of \emph{Proceedings of Machine Learning Research},
  pages 7695--7705, 2020.

\bibitem[Kunin et~al.(2024)Kunin, Ravent{\'o}s, Domin{\'e}, Chen, Klindt, Saxe,
  and Ganguli]{Kunin:2024}
Daniel Kunin, Allan Ravent{\'o}s, Cl{\'e}mentine Domin{\'e}, Feng Chen, David
  Klindt, Andrew Saxe, and Surya Ganguli.
\newblock Get rich quick: Exact solutions reveal how unbalanced initializations
  promote rapid feature learning.
\newblock In \emph{Advances in Neural Information Processing Systems},
  volume~37, 2024.

\bibitem[Srebro et~al.(2005)Srebro, Rennie, and Jaakkola]{srebro2005maximum}
Nathan Srebro, Jason D.~M. Rennie, and Tommi~S. Jaakkola.
\newblock Maximum-margin matrix factorization.
\newblock In \emph{Advances in Neural Information Processing Systems},
  volume~17, pages 1329--1336, 2005.

\bibitem[Srivastava et~al.(2014)Srivastava, Hinton, Krizhevsky, Sutskever, and
  Salakhutdinov]{srivastava2014dropout}
Nitish Srivastava, Geoffrey Hinton, Alex Krizhevsky, Ilya Sutskever, and Ruslan
  Salakhutdinov.
\newblock Dropout: A simple way to prevent neural networks from overfitting.
\newblock \emph{Journal of Machine Learning Research}, 15\penalty0
  (56):\penalty0 1929--1958, 2014.

\bibitem[Widom(1965)]{widom1965equation}
B.~Widom.
\newblock Equation of state in the neighborhood of the critical point.
\newblock \emph{The Journal of Chemical Physics}, 43\penalty0 (11):\penalty0
  3898--3905, 1965.
\newblock \doi{10.1063/1.1696618}.

\end{thebibliography}

\newpage
\appendix

\section{Reduction of deep linear networks to the Landau form}
\label{app:landau}

Here we carry out the three steps that take a regularized deep linear network from \eqref{eq:objective1} to the single-variable Landau potential \eqref{eq:landau-critical}: minimizing the regularizer over layer factorizations at fixed $v^\top = W_K\cdots W_1$, averaging over multiplicative hidden-layer noise, and minimizing over the predictor direction $u$ near the continuous transition at $q=K$.

\subsection{Minimizing the regularizer over factorizations}
\label{app:induced}

At fixed effective weights $v^\top = W_K\cdots W_1$, minimizing the regularizer in \eqref{eq:objective1} over the individual layers turns it into a penalty on $v$ alone (see \citep{srebro2005maximum} for $K=2$; for general depth see \citep{Tibshirani:2021,Dai:2021}). When $v=0$, the regularizer is minimized uniquely by setting every weight matrix to zero. For $v\neq 0$, write $a_\ell = \normF{W_\ell}$ for the Frobenius norm of layer $\ell$. Because the Frobenius norm is submultiplicative, the norm of the product never exceeds the product of the layer norms,
\begin{equation}
  \normtwo{v}=\normF{W_K\cdots W_1}\le\prod_{\ell=1}^K a_\ell .
\end{equation}
Applying the arithmetic--geometric mean inequality to $a_1^q,\dots,a_K^q$ then bounds the regularizer from below,
\begin{equation}
  \frac1K\sum_{\ell=1}^K a_\ell^q\;\ge\;\Big(\prod_{\ell=1}^K a_\ell\Big)^{q/K}\;\ge\;\normtwo{v}^{q/K}.
  \label{eq:amgm}
\end{equation}
Whenever every hidden layer has width $d_\ell\ge 1$, we can reach this bound explicitly by writing $v=\normtwo{v}\,u$ with $\normtwo{u}=1$, choosing arbitrary unit vectors $z_\ell\in\mathbb{R}^{d_\ell}$ in the hidden layers, and setting
\begin{equation}
  W_1=\normtwo{v}^{1/K}z_1u^\top,\qquad
  W_\ell=\normtwo{v}^{1/K}z_\ell z_{\ell-1}^\top\quad (2\le\ell\le K-1),\qquad
  W_K=\normtwo{v}^{1/K}z_{K-1}^\top .
  \label{eq:attaining}
\end{equation}
Multiplying these matrices together recovers $W_K\cdots W_1 = v^\top$, while each layer has Frobenius norm $\normtwo{v}^{1/K}$, establishing \eqref{eq:balanced} and the reduced loss \eqref{eq:effective-loss}. Conversely, any minimizing factorization saturates both inequalities in \eqref{eq:amgm}: equality in the first makes all layer norms $a_\ell$ equal, and equality in the second makes the layers aligned rank-one matrices of the form \eqref{eq:attaining}.

\subsection{Multiplicative noise}
\label{app:noise}

With multiplicative noise on the hidden layers (\cref{sec:noise}), layer $\ell$ is multiplied by $D_\ell = \diag(\epsilon^{(\ell)})$, whose entries $\epsilon^{(\ell)}_j$ are independent of the data and of one another, with mean $1$ and variance $\nu_\ell$; for inverted Bernoulli dropout at drop rate $p_\ell$, $\nu_\ell = p_\ell/(1-p_\ell)$ \citep{srivastava2014dropout}. For a fixed noise draw, the network computes $f_{\epsilon,W}(x) = g_\epsilon^\top x$ with $g_\epsilon^\top = W_K D_{K-1} W_{K-1}\cdots D_1 W_1$. Because each mask has unit mean, $\E_\epsilon[g_\epsilon] = v$, and averaging the squared error over both the dataset and the noise gives
\begin{equation}
  \E_{x,y,\epsilon}\Big[\big(f_{\epsilon,W}(x)-y\big)^2\Big]=\E[y^2]-2c^\top v+\tr\!\big(\Sigma\,\E_\epsilon[g_\epsilon g_\epsilon^\top]\big).
\end{equation}

The noise enters only through the second moment $\E_\epsilon[g_\epsilon g_\epsilon^\top]$, which penalizes concentrating the signal onto a few hidden units. Holding the noise in every layer except $\ell$ fixed, we decompose $g_\epsilon = \sum_{j=1}^{d_\ell} \epsilon^{(\ell)}_j a_j$, where $a_j \in \mathbb{R}^d$ is the contribution passing through unit $j$ of layer $\ell$ and $w = \sum_{j=1}^{d_\ell} a_j$ corresponds to $D_\ell = I$. Averaging over layer $\ell$ gives
\begin{equation}
  \E_{\epsilon^{(\ell)}}\big[g_\epsilon g_\epsilon^\top\big]=w\,w^\top+\nu_\ell\sum_{j=1}^{d_\ell}a_ja_j^\top\;\succeq\;\Big(1+\frac{\nu_\ell}{d_\ell}\Big)w\,w^\top ,
\end{equation}
because $\sum_{j=1}^{d_\ell} a_j a_j^\top - \frac{1}{d_\ell} w w^\top = \sum_{j=1}^{d_\ell} (a_j - w/d_\ell)(a_j - w/d_\ell)^\top \succeq 0$, with equality if and only if all $d_\ell$ units carry an equal share $a_j = w/d_\ell$. Applying this inequality layer by layer from $\ell=1$ to $K-1$ yields
\begin{equation}
  \E_\epsilon\big[g_\epsilon g_\epsilon^\top\big]\succeq\prod_{\ell=1}^{K-1}\Big(1+\frac{\nu_\ell}{d_\ell}\Big)\,v\,v^\top ,
  \qquad\text{so}\qquad
  \tr\!\big(\Sigma\,\E_\epsilon[g_\epsilon g_\epsilon^\top]\big)\ge(1+\bar\nu)\,v^\top\Sigma v .
\end{equation}

This equal-sharing bound and the regularizer bound \eqref{eq:amgm} are saturated simultaneously when we choose signed unit vectors $z_\ell\in\{\pm 1/\sqrt{d_\ell}\}^{d_\ell}$ in the balanced factorization \eqref{eq:attaining}. Every weight matrix retains Frobenius norm $\normtwo{v}^{1/K}$, while the noisy predictor simplifies to
\begin{equation}
  g_\epsilon^\top=\normtwo{v}\prod_{\ell=1}^{K-1}\big(z_\ell^\top D_\ell z_\ell\big)\,u^\top,\qquad
  z_\ell^\top D_\ell z_\ell=\frac1{d_\ell}\sum_{j=1}^{d_\ell}\epsilon^{(\ell)}_j .
\end{equation}
Each layer average $z_\ell^\top D_\ell z_\ell$ has mean $1$ and second moment $1 + \nu_\ell/d_\ell$, giving $\E_\epsilon[g_\epsilon g_\epsilon^\top] = (1+\bar\nu) v v^\top$. Writing $v = b^2 u$ with $\normtwo{u} = 1$ therefore yields \eqref{eq:noise-loss}: averaging over the noise simply replaces $\Sigma$ by $(1+\bar\nu)\Sigma$.

\subsection{Minimizing over directions near the transition}
\label{app:landau-form}

We now specialize to $q=K$, with $\Sigma$ standing for $(1+\bar\nu)\Sigma$ when multiplicative noise is present. Away from $v=0$, setting the gradient of \eqref{eq:effective-loss} to zero gives the exact stationarity condition $\big(\Sigma + \frac{K\gamma}{2\normtwo{v}}I\big)v = c$, which is used directly to construct the linear mean-field weights in \cref{sec:landau-init-linear-results}.

Near the continuous transition at $\gc = 2\normtwo{c}/K$, we write $t = \gc - \gamma$, with $t>0$ in the nontrivial phase $\gamma<\gc$, and eliminate the unit direction $u$ from \eqref{eq:radial} at fixed small $b$. Setting $e = c/\normtwo{c}$ and substituting $K\gamma = 2\normtwo{c} - Kt$ into \eqref{eq:radial} gives
\begin{equation}
  \cL^{\min}_\gamma(u;b)-\E[y^2]=-Kt\,b^2+2\normtwo{c}\,(1-e^\top u)\,b^2+(u^\top\Sigma u)\,b^4 .
\end{equation}
Here $-Kt\,b^2$ is independent of direction, while the alignment cost $2\normtwo{c}(1-e^\top u)b^2$ is nonnegative and vanishes only at $u=e$, where $u^\top\Sigma u$ takes the value $A_e = e^\top\Sigma e = c^\top\Sigma c/\normtwo{c}^2$. Tilting $u$ away from $e$ by a small angle $\theta$ raises this cost quadratically as $\normtwo{c}\,\theta^2 b^2$, whereas $(u^\top\Sigma u)b^4$ can drop below $A_e b^4$ by at most $O(\theta b^4)$ when $\Sigma$ is anisotropic. Balancing the two sets the optimal tilt at $\theta = O(b^2)$, which lowers the loss only at order $O(b^6)$ and keeps $u = e$ optimal to leading order. Explicitly, writing $u = e\cos\theta + w\sin\theta$ with a unit vector $w \perp e$ and minimizing first over $\theta$ and then over $w$, we obtain the Landau potential
\begin{equation}
  \cL(b)\equiv\min_{\normtwo{u}=1}\cL^{\min}_\gamma(u;b)
  =\E[y^2]-Kt\,b^2+A_e\,b^4-\frac{\normtwo{(I-ee^\top)\Sigma e}^2}{\normtwo{c}}\,b^6+O(b^8).
  \label{eq:quartic-with-b6}
\end{equation}
The $O(b^6)$ correction vanishes whenever $e$ is an eigenvector of $\Sigma$, and when $\Sigma$ is isotropic $u^\top\Sigma u = A_e$ in every direction, making the quartic potential exact for all $b$. For a general covariance $\Sigma$, $b_*^2 = \frac{K}{2A_e}t + O(t^2)$ near the transition, so the $O(b^6)$ term enters $\cL_{\min}$ only at order $t^3$ and leaves the critical exponents of \cref{sec:mean-field} unchanged.

Probing the critical response of $b$ requires an external source $-h\,b = -h\sqrt{\normtwo{v}}$ linear in $b$, because perturbing the data cross-moment $c = \E[xy]$ couples to $b^2 = \normtwo{v}$ and merely shifts $\gc$. For this reason we add $-h\,b$ directly to the training objective in \cref{sec:numerical-exponents} when measuring $\delta$ and $\gamma_\chi$.

\section{Scaling relations beyond the quartic form}
\label{app:homogeneity}

To derive the scaling relations \eqref{eq:scaling-relations} without assuming a polynomial Landau potential, we work directly from the homogeneity hypothesis \citep{widom1965equation,kardar_book,chakravarty_jain_2021}. Near $\gamma=\gc$, let $t=\gc-\gamma$ measure the distance to criticality and let $h\ge 0$ be a small probe source coupled linearly to the order parameter through $-h\,b$. Writing $\cL_s(t,h)$ for the singular part of the minimized loss around $(t,h)=(0,0)$ after subtracting $\E[y^2]$ and any smooth background, we assume that for every rescaling factor $\mu>0$,
\begin{equation}
  \cL_s(t,h)=\mu^{-y_{\cL}}\,\cL_s\big(\mu^{y_t}t,\;\mu^{y_h}h\big).
  \label{eq:homogeneity}
\end{equation}
For $t\neq 0$, we may choose $\mu=|t|^{-1/y_t}$. Introducing the combinations $2-\alpha=y_{\cL}/y_t$ and $\Delta=y_h/y_t$ puts \eqref{eq:homogeneity} into the two-branch scaling form
\begin{equation}
  \cL_s(t,h)=|t|^{2-\alpha}\,\Phi_\pm\!\left(\frac{h}{|t|^\Delta}\right),
\end{equation}
where $\Phi_+$ and $\Phi_-$ describe the nontrivial ($t>0$) and trivial ($t<0$) sides of the transition. Because $-h$ multiplies $b$ linearly in the objective, differentiating with respect to $h$ gives the order parameter,
\begin{equation}
  b(t,h)=-\frac{\partial\cL_s}{\partial h}=|t|^{2-\alpha-\Delta}\,\mathcal{B}_\pm\!\left(\frac{h}{|t|^\Delta}\right),
\end{equation}
with $\mathcal{B}_\pm(x)=-\Phi'_\pm(x)$.

The three scaling relations come from matching this expression to the definitions of the critical exponents in \cref{sec:exponent-definitions}. First, sending $h\to 0^+$ on the nontrivial side ($t>0$), where $\mathcal{B}_+(0^+)>0$, gives $b(t,0^+)\sim t^{2-\alpha-\Delta}$, so comparing with $b\sim t^\beta$ identifies $\beta=2-\alpha-\Delta$. Differentiating once more with respect to $h$ gives the zero-field susceptibility
\begin{equation}
  \chi(t,0^+)=\left.\frac{\partial b}{\partial h}\right|_{h\to 0^+}\sim|t|^{2-\alpha-2\Delta}.
\end{equation}
Matching this power to $\chi\sim|t|^{-\gamma_\chi}$ fixes $\gamma_\chi=2\Delta+\alpha-2$, and eliminating $\Delta$ between the expressions for $\beta$ and $\gamma_\chi$ yields the Rushbrooke relation $\alpha+2\beta+\gamma_\chi=2$.

Next, suppose we hold $h>0$ fixed and approach the critical point $t\to 0$. Because a positive source lifts the kink at the origin, the order parameter approaches a finite, positive limit $b(0,h)>0$. For the prefactor $|t|^\beta$ in $|t|^\beta\mathcal{B}_\pm(h/|t|^\Delta)$ to cancel out as $t\to 0$, both branches $\mathcal{B}_\pm(x)$ have to grow as $x^{\beta/\Delta}$ at large argument $x$, which leaves $b(0,h)\sim h^{\beta/\Delta}$. Comparing this with the critical-response law $b(0,h)\sim h^{1/\delta}$ sets $\Delta=\beta\delta$. Substituting $\Delta=\beta\delta$ back into $\beta=2-\alpha-\Delta$ and $\gamma_\chi=2\Delta+\alpha-2=\Delta-\beta$ then gives the Griffiths relation $\alpha+\beta(1+\delta)=2$ and the Widom relation $\gamma_\chi=\beta(\delta-1)$, while the equation of state takes the scaling form
\begin{equation}
  b(t,h)=|t|^\beta\,\mathcal{B}_\pm\!\left(\frac{h}{|t|^{\beta\delta}}\right).
  \label{eq:scaling-eos}
\end{equation}

\paragraph{Data collapse.}
Equation \eqref{eq:scaling-eos} implies that measurements of $b(t,h)$ taken across different values of $t$ and $h$ collapse onto the two master curves $\mathcal{B}_\pm$ when $b/|t|^\beta$ is plotted against $h/|t|^{\beta\delta}$. For such a plot to serve as a genuine test of scaling rather than a fit, the exponents $\beta$ and $\delta$ need to be measured independently beforehand, since choosing $h/|t|^{\beta\delta}$ as the horizontal axis already builds in $\Delta=\beta\delta$. The source $h$ also has to couple linearly to the same order parameter $b$ across all runs, as in \eqref{eq:numerical-objective}. Finally, \eqref{eq:homogeneity} is an additional physical hypothesis beyond the $q/K$ classification. At finite width or on a finite dataset, subleading terms in the loss can cause apparent slopes to drift over a limited range of $t$ without changing the asymptotic critical behaviour; observing genuine non-mean-field scaling, for instance under stochastic gradient noise, would require a well-defined large-system limit in which the exponents settle to new values that still obey \eqref{eq:scaling-relations} and collapse the equation of state.

\end{document}